\documentclass[letterpaper]{article}
\usepackage[preprint]{aaai2027}
\usepackage[hyphens]{url}
\usepackage{graphicx}
\usepackage{natbib}
\usepackage{caption}
\usepackage{booktabs}
\usepackage{amsmath}
\usepackage{amssymb}
\usepackage{mathtools}
\usepackage[table]{xcolor}
\usepackage{colortbl}
\usepackage{cleveref}
\crefname{figure}{Figure}{Figures}
\Crefname{figure}{Figure}{Figures}
\crefname{table}{Table}{Tables}
\Crefname{table}{Table}{Tables}
\crefname{section}{Section}{Sections}
\Crefname{section}{Section}{Sections}
\crefname{equation}{Eq.}{Eqs.}
\Crefname{equation}{Eq.}{Eqs.}

\definecolor{UniRig}{RGB}{248, 206, 204}
\definecolor{FirstPlace}{RGB}{213, 232, 212}
\definecolor{SecondPlace}{RGB}{218, 232, 252}

\title{RfM: Zero-Shot Rigging from Video Diffusion Models}
\author{
    Shuohan Tao\textsuperscript{\rm 1},
    Shunyuan Zheng\textsuperscript{\rm 2},
    Boyao Zhou\textsuperscript{\rm 2}\corresponding
}
\affiliations{
    \textsuperscript{\rm 1}Georgia Institute of Technology\\
    \textsuperscript{\rm 2}Ant Group
}

\begin{document}

\maketitle

\begin{abstract}
We present Rig-from-Motion (RfM), a zero-shot framework that rigs a static 3D mesh using motion priors from a pretrained video diffusion model and generates physically plausible free-view animations.
Unlike learning-based rigging methods, which rely on large manually rigged 3D datasets, our method requires no rigged training data and generalizes across diverse 3D asset categories.
Given a static mesh and VLM-generated text motion probes, RfM optimizes shared skinning weights and prompt-specific motion sequences via Score Distillation Sampling (SDS) while distilling a compact, animatable skeleton for motion-evidenced articulations.
Our core technical design is a stochastic skeleton representation in which candidate joints from a dense medial initialization are gated by Hard Concrete random variables that modulate dynamic rotation residuals, enabling differentiable selection of compact skeletal structure jointly with kinematics and skinning.
We further introduce spatial-frequential sparsity, self-intersection, and gravity regularizations as plausibility proxies to obtain concise, physically plausible rigs and animations.
Qualitative and quantitative evaluations on in-distribution and out-of-distribution assets show that RfM provides a compelling data-free alternative to supervised and geometric rigging methods.
\end{abstract}

\begin{links}
    \link{Project page}{https://shuohantao.github.io/rfm-project/}
\end{links}

\section{Introduction}
\label{sec:intro}
3D character animation plays a crucial role across filmmaking and video games~\cite{peng2024charactergen, holden2015learning}. Within this pipeline, skeletal rigging—creating an internal skeleton and binding it to the mesh surface—remains a major bottleneck, traditionally requiring manual work and specialized expertise. Automating rigging has therefore been a long-standing goal in computer graphics.

To automate this process, early approaches relied on algorithmic and geometric heuristics~\cite{baran2007automatic,tagliasacchi2009curve}, such as medial-axis extraction. Although training-free, they typically assume clean, watertight shapes matching standard templates and struggle with unconventional or stylized assets.

Data-driven methods address template-free rigging via deep learning. Pioneered by RigNet~\cite{xu2020rignet}, recent models~\cite{zhang2025unirig, liu2025riganything, song2025magicarticulate, song2025puppeteer, deng2025anymate, guo2025make} predict skeletons and skinning weights using graph, coarse-to-fine, or autoregressive architectures trained on large artist-rigged datasets~\cite{deitke2023objaverse1, deitke2023objaverse2}. Yet inferring rigs from static geometry alone misses \textbf{dynamic characteristics}, and supervised training induces \textbf{overfitting} to dataset conventions, limiting generalization to out-of-distribution topologies.

Can we rig diverse static meshes without seeing a single rigged 3D example? Large-scale video diffusion models~\cite{wang2023modelscope, ho2022video, blattmann2023stable} capture rich implicit priors of real-world motion and articulation, which differentiable rendering bridges to 3D parameters. Combined with Score Distillation Sampling (SDS)~\cite{poole2023dreamfusion}, video priors have driven dynamic 4D generation~\cite{bahmani20244dfy, ling2024align} and physics simulation~\cite{lin2025omniphysgs}.
While these works generate motion, they typically deform a holistic scene or assume the underlying articulated structure is already known. Prior unsupervised articulation-discovery methods~\cite{yang2021viser, noguchi2022watch, yang2022banmo, bae2022neural, yao2025riggs} recover skeletons from motion cues without rig labels, but require observed multi-view, casual, or volumetric video sequences of the target object, whereas generative part-based approaches~\cite{zhang2025stable} still rely on rigged 3D training data. The closest video-SDS work, AKD~\cite{li2025articulated}, animates a character using video priors, yet requires a pre-defined skeleton as input. Inferring both a compact skeleton and skinning weights from a static mesh without rigged 3D supervision remains open.

In this paper, we introduce Rig-from-Motion (RfM), to our knowledge the first framework to rig a single static mesh from a pretrained video generative prior without any rigged 3D training data.
We frame rigging as a per-mesh optimization problem driven by video SDS across VLM-generated motion prompts that share skeleton and skinning parameters while probing major functional articulations.
A key component of our method is a stochastic skeleton representation that selects a compact, plausible bone structure from a dense candidate set during motion optimization.
Specifically, we voxelize and Gaussian-smooth the input mesh to fuse multi-shell components before medial surface thinning and minimum spanning tree construction, yielding a dense candidate skeleton. While optimization only prunes and merges candidates rather than adding new joints, this dense initialization already lies close to reference rigs across diverse meshes, making joint selection the central challenge.
We assign each degree-2 candidate joint a Hard Concrete random variable that differentiably gates its dynamic rotation residual, paired with a spatial-frequential $L_0$ regularization to retain motion-evidenced articulations while pruning redundant joints.
We model dense skinning weights via radial basis functions (RBF) with learnable radii and deform the mesh via forward kinematics and linear blend skinning.
Finally, we incorporate self-intersection and gravity regularizations as plausibility proxies to promote physically plausible motion and ground contact.
Experiments show that RfM produces reusable rigs and physically plausible animations across diverse 3D meshes, including out-of-distribution assets.

In summary, our main contributions are as follows:
\begin{itemize}
    \item We introduce RfM, a zero-shot rigging framework that distills motion priors from a pretrained video diffusion model to rig a static 3D mesh without any rigged 3D training data.
    \item We propose a stochastic skeleton representation that pairs Hard Concrete motion-residual gates with a spatial-frequential $L_0$ penalty to differentiably select a compact skeletal structure from a dense medial initialization jointly with kinematics and skinning.
    \item We integrate spatial-\hspace{0pt}frequential sparsity, self-\hspace{0pt}intersection, and gravity regularizations to obtain concise, animatable rigs and physically plausible motions across diverse in-distribution and out-of-distribution meshes.
\end{itemize}
\begin{figure*}[t]
    \centering
    \includegraphics[width=\textwidth]{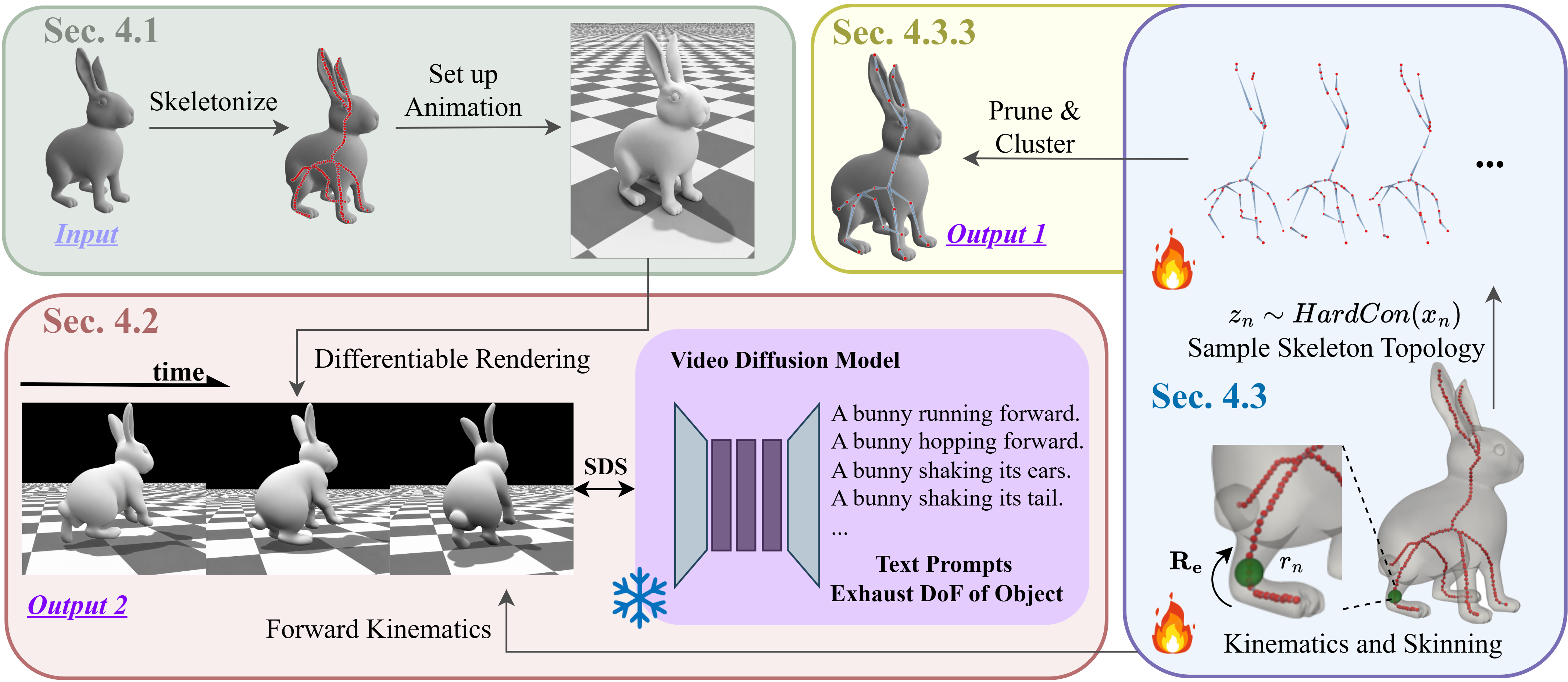}
    \vspace{-4pt}
    \caption{\textbf{Overview of our zero-shot rigging framework.} Given a static mesh and VLM-generated motion prompts, we initialize a dense medial candidate skeleton and jointly optimize prompt-specific kinematics, shared RBF skinning weights, and Hard Concrete joint gates under video SDS. Postprocessing prunes inactive chain joints and merges nearby junctions into a compact rig.}
    \label{fig:pipeline}
    \vspace{-8pt}
\end{figure*}
\section{Related Work}
\label{sec:2}
\subsection{Automatic Rigging}
The automation of skeletal rigging has evolved from geometric heuristics to learning-based and motion-driven models.

\noindent\textbf{Algorithmic and Geometric Methods.} Early rigging methods relied on geometric analysis of the input mesh~\cite{tagliasacchi2009curve, wade2000automated, katz2003hierarchical}, such as medial-axis fitting in Pinocchio~\cite{baran2007automatic}, shape decomposition~\cite{huang2009shape}, mesh contraction~\cite{au2008skeleton}, or voxel cores~\cite{yan2018voxel}. While data-free, these heuristics assume clean, manifold shapes or category templates and struggle on complex or non-standard assets.

\noindent\textbf{Learning-Based and Motion-Driven Methods.} Supervised methods~\cite{liu2019neuroskinning,ma2023tarig,wang2024towards} train neural networks on artist-rigged 3D datasets to map mesh geometry directly to rigs. Following RigNet~\cite{xu2020rignet}, recent models including UniRig~\cite{zhang2025unirig}, MagicArticulate~\cite{song2025magicarticulate}, Puppeteer~\cite{song2025puppeteer}, AnyMate~\cite{deng2025anymate}, Make-It-Animatable~\cite{guo2025make}, and RigAnything~\cite{liu2025riganything} adopt unified, coarse-to-fine, or autoregressive architectures, while SP4D~\cite{zhang2025stable} generates multi-view kinematic part videos that lift to skeletons and skinning weights. Despite strong in-domain performance, all rely on curated rigged 3D training data, limiting generalization to out-of-distribution assets. Conversely, unsupervised motion-driven methods such as ViSER~\cite{yang2021viser}, Watch It Move~\cite{noguchi2022watch}, BANMo~\cite{yang2022banmo}, Neural Marionette~\cite{bae2022neural}, and RigGS~\cite{yao2025riggs} infer articulation without rig labels, but require observed multi-view, casual, or volumetric video sequences of the target object rather than rigging a single static mesh.

\subsection{Differentiable Rendering}
Differentiable rendering enables image-space objectives to optimize 3D
representations~\cite{liu2019soft,peng2021shape}. Recent representations such
as NeRF~\cite{mildenhall2020nerf} and 3D Gaussian Splatting
\cite{kerbl20233d} have extended this capability to efficient novel-view
synthesis. Their dynamic extensions model deforming scenes by attaching
renderable primitives to lower-dimensional deformation or articulation
structures~\cite{luiten2024dynamic,yang2024deformable,liudynamic,
li2024animatable}.
\subsection{Score Distillation Sampling}
The recent success of large-scale generative models, particularly diffusion models, has provided a powerful new source of prior knowledge about the natural world. 
Specifically, Score Distillation Sampling (SDS), first introduced in DreamFusion~\cite{poole2023dreamfusion}, is a powerful technique to harness this knowledge. SDS allows a pre-trained frozen diffusion model to be used as a loss function, guiding the optimization of a 3D representation (e.g., a NeRF or 3DGS) to be consistent with the model's learned prior.
This concept has been rapidly adopted for 3D and 4D content creation. For example, 4D-fy~\cite{bahmani20244dfy} and Align Your Gaussians~\cite{ling2024align} leverage SDS with text-to-video diffusion models to generate dynamic 4D scenes of deforming objects from a text prompt. OmniPhysGS~\cite{lin2025omniphysgs} further showed that these generative priors can be used to guide physics-based simulations, demonstrating their versatility.
While these methods effectively generate motion, they typically deform a holistic 3D representation and do not infer a structured, reusable, articulated skeleton suitable for downstream animation pipelines. Beyond SDS optimization, recent works also leverage synthesized videos or internal features of video generators directly for 3D geometry and extreme camera pose estimation without SDS, such as JOG3R~\cite{huang2025jog3r}, PoseCrafter~\cite{mao2025posecrafter}, and ExPose~\cite{yoon2026expose}. While these works target camera and scene geometry from images, RfM distills object articulation into an explicit rig via differentiable rendering.
The work most adjacent to ours is AKD~\cite{li2025articulated}, which generates plausible motion from video priors. Crucially, their method requires a pre-rigged 3D asset as input and focuses solely on optimizing motion for that fixed rig. On the contrary, our RfM jointly infers skeletal structure, skinning weights, and animations from a static mesh.

\section{Preliminaries}

\subsection{Video Score Distillation Sampling}
\label{sds}

We use video score distillation sampling (SDS) to transfer a motion prior from a frozen video diffusion model to the rig parameters. At each optimization step, we sample one motion prompt, render the deformed mesh into a video, encode it into a latent $z$ via the frozen VAE, and add Gaussian noise $\epsilon$ at a timestep $t$ drawn uniformly from the central $96\%$ of the diffusion schedule (shared across all prompts to avoid unstable gradients at extreme noise levels). Using a single denoiser pass to reconstruct the clean latent $\hat{z}$, the SDS gradient is
\begin{equation}
    \label{eq:sds_gradient}
    \nabla_z \mathcal{L}_{\mathrm{SDS}}
    = \mathbb{E}_{t,\epsilon}
    \left[w(t)\bigl(z-\hat{z}\bigr)\right],
\end{equation}
where $w(t)$ is the timestep-dependent weight. Because no video is generated from pure noise and gradients update only the kinematic, skinning, and skeleton-gating parameters through a fixed renderer and linear blend skinning, object identity and unactuated parts are naturally preserved. Remaining SDS details are given in the supplementary material.

\subsection{Hard Concrete Joint Gates}
\label{sec:hard}

To obtain a compact skeleton, each candidate joint is assigned a differentiable Hard Concrete gate~\cite{louizos2018learning}. Given a learnable logit $x_n$ and $u_n\sim\mathcal{U}(0,1)$, a gate is sampled as
\begin{align}
    s_n &= \operatorname{Sigmoid}\!\left(
    \frac{\log u_n-\log(1-u_n)+x_n}{T}\right),
    \label{eq:hc2}\\
    z_n &= \operatorname{clip}_{[0,1]}
    \bigl(s_n(\zeta-\gamma)+\gamma\bigr),
    \label{eq:hc4}
\end{align}
where $T$ is the temperature and $\gamma<0<1<\zeta$ stretches the Binary Concrete sample before clipping. Its nonzero probability gives a differentiable expected $L_0$ penalty:
\begin{equation}
    \label{eq:hard_activation}
    \begin{aligned}
        \Pr(z_n\neq 0)
        &= \operatorname{Sigmoid}\!\left(
        x_n-T\log\frac{-\gamma}{\zeta}\right),\\
        \mathcal{L}_0
        &= \sum_{n=1}^{N}\Pr(z_n\neq0).
    \end{aligned}
\end{equation}
The full mixed density, including its point masses and implementation details, is included in the supplementary material.

\section{Method}

Given an input mesh normalized to a canonical unit volume with a known facing direction and $P$ VLM-generated text motion prompts, RfM constructs a dense candidate skeleton (\cref{sec:4.1}), animates fixed normal-shaded surface Gaussians across $P$ motion sequences sharing skeleton and skinning parameters (\cref{sec:animation}), and jointly optimizes motion, skinning radii, and Hard Concrete joint gates in a warmup-then-sparsification schedule (\cref{sec:skeleton}); see \cref{fig:pipeline}.

\subsection{Dense Skeleton Initialization}\label{sec:4.1}
\begin{figure}[htbp]
    \centering
    \includegraphics[width=\linewidth]{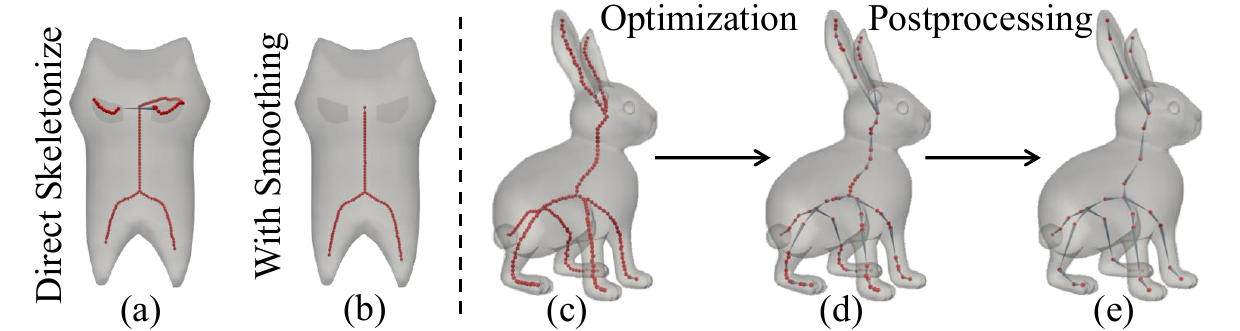}
    \vspace{-4pt}
    \caption{\textbf{Left: Comparison between (a) vanilla skeletonization algorithm and (b) our modified version.} Our version is robust when the input mesh is composed of several component meshes. \textbf{Right: Visualization of skeleton topology after each stage of our pipeline}, from (c) to (e).}
    \label{fig:skele_change}
    \vspace{-8pt}
\end{figure}

To obtain a discrete medial surface representation of meshes, we voxelize the mesh to construct a binary occupancy grid $V \in \{0,1\}^{N_x \times N_y \times N_z}$. We then apply a 3D Gaussian smoothing filter with standard deviation $\sigma$:
\begin{equation}
V_\sigma(\mathbf{x}) = V(\mathbf{x}) * G(\mathbf{x}; \sigma),
\end{equation}
where $*$ denotes 3D convolution.
This dilation fuses nearby shells—such as armor or decorative attachments—into a single volume to avoid spurious branches (\cref{fig:skele_change}(a--b)). We binarize $V_\sigma$ at threshold 0.5 and apply 3D medial surface thinning~\cite{lee1994building}, yielding voxel centers as candidate joints. We connect these centers into a minimum spanning tree via Prim's algorithm~\cite{prim1957shortest} and root the hierarchy at the node closest to the mesh center of mass.

To decouple candidate density from voxel resolution, we traverse each skeletal chain from its leaf and greedily prune intermediate nodes so consecutive joints are spaced by at least $d_\text{min}$. Because subsequent optimization only prunes and merges candidates and cannot add missed joints or alter connectivity beyond merging, initialization recall sets a lower bound on geometric error. Across all 14,580 RigXL meshes, one-sided J2J/J2B/B2B distances from ground-truth rigs to our dense initial skeleton average $1.29/0.84/1.21$ ($\times 10^{-2}$) and stay below $2.55/1.70/2.44$ ($\times 10^{-2}$) on $95\%$ of meshes—well below all methods' errors in \cref{tab:quan_full}—confirming that joint selection rather than initialization is the bottleneck.

\subsection{Animation Setup}\label{sec:animation}
To expose mesh geometry to the video prior without an appearance objective, we sample 3D Gaussians~\cite{kerbl20233d} once on the canonical mesh faces and initialize fixed grayscale colors from their interpolated surface normals. Gaussian scale, orientation, opacity, and color remain fixed throughout optimization; only 3D Gaussian centers deform via forward kinematics (FK) and linear blend skinning (LBS), so SDS gradients update solely the skeleton gating, kinematics, and skinning parameters (details in the supplement).
We parameterize per-edge axis-angle rotations $\mathbf{R_e}\in\mathbb{R}^{P\times T \times N\times M\times3}$, stored at parent nodes across $P$ prompts, $T$ frames, $N$ joints, and up to $M$ child edges per node. Each joint $n$ at $\mathbf{p}_n$ has a positive learnable radius $r_n > 0$, defining RBF skinning weights over the $K$ nearest joints $N_k(i)$ of vertex $\mathbf{v}_i$:
\begin{equation}
w_{i,n} =
\begin{cases}
\dfrac{\phi\!\left( \lVert\mathbf{v}_i - \mathbf{p}_n\rVert / r_n \right)}{\sum_{m \in N_k(i)} \phi\!\left( \lVert\mathbf{v}_i - \mathbf{p}_m\rVert / r_m \right)}, & n \in N_k(i), \\[8pt]
0, & n \notin N_k(i),
\end{cases}
\end{equation}
where $\phi$ is a Gaussian RBF kernel. We deform the mesh to each frame via FK and LBS, render the surface Gaussians from randomly sampled static cameras, and compute the SDS gradient in \cref{sds}.

Following \citet{li2025articulated}, we render over a checkerboard ground ($y=0$) and dark skybox, and apply ground-penetration and motion-smoothness regularizations to encourage physically plausible motion (\cref{eq:lground,eq:lsmooth}), where $V$ is the mesh vertex set, $\langle \cdot \rangle_{i,t}$ averages over vertices and frames, and $\frac{d^2\mathbf{v}_i(t)}{dt^2}$ is approximated by central finite differences (omitting ground and gravity terms for swimming or flying prompts):
\begin{equation}
\label{eq:lground}
    L_{\text{ground}} = \frac{1}{|V|} \sum_{v \in V} \operatorname{ReLU}(-v_y).
\end{equation}
Because $L_{\text{ground}}$ alone allows characters to float above $y=0$, we pair it with a gravity proxy bounded below by the $10^3\times$ stronger $L_{\text{ground}}$ penalty:
\begin{equation}
    \label{eq:lsmooth}
    L_{\text{smooth}} = \left\langle \left\| \frac{d^2 \mathbf{v}_{i}(t)}{dt^2} \right\| \right\rangle_{i,t}, \quad L_{\text{gravity}} = \frac{1}{|V|} \sum_{v \in V} v_y.
\end{equation}
To mitigate self-intersections, each dense joint $n$ carries a spherical barrier of radius $q_n$ equal to its distance to the nearest canonical vertex, penalizing intrusion by non-local joints:
\begin{equation}
\begin{aligned}
L_{\text{crossing},m,n} ={}& \mathbb{I}\!\left(d_T(m, n) \ge 10\right)\\
&\cdot \operatorname{ReLU}\!\left(q_n - \|\mathbf{p}_m - \mathbf{p}_n\|\right),
\end{aligned}
\end{equation}
where $d_T(m, n)$ is tree-hop distance; since meshes are unit-normalized and resampled at $d_{\min}$, 10 hops span a consistent fraction of object scale.
\begin{table*}[t]
    \centering
    {\small\setlength{\tabcolsep}{10pt}\begin{tabular}{@{}lcccccc@{}}
\toprule
Metric & RigNet & UniRig & MagicArti. & Puppeteer & AnyMate & Ours \\
\midrule
J2B ($\times 10^{-2}$) $\downarrow$ & 8.24 & \underline{2.96} & 5.34 & 4.01 & 3.97 & \textbf{2.86} \\
J2J ($\times 10^{-2}$) $\downarrow$ & 9.98 & \textbf{4.21} & 6.72 & 5.55 & 5.62 & \underline{5.50} \\
B2B ($\times 10^{-2}$) $\downarrow$ & 7.87 & \textbf{2.87} & 5.08 & 3.87 & 3.88 & \underline{3.08} \\
\midrule
Completeness $\uparrow$ & 2.90 & 3.49 & \underline{3.83} & 3.67 & 3.75 & \textbf{4.11} \\
Conciseness $\uparrow$ & 2.86 & 3.75 & 3.74 & \textbf{4.00} & 2.15 & \underline{3.99} \\
Correctness $\uparrow$ & 2.61 & 3.63 & 3.22 & \underline{3.89} & 2.21 & \textbf{4.08} \\
\bottomrule
\end{tabular}
}
    \caption{\textbf{Quantitative comparison on RigXL subset.} The \textbf{optimal} and \underline{suboptimal} methods of each metric are highlighted. On the top, we evaluate methods with computational metrics,
    while we conduct user study on the bottom.}
    \label{tab:quan_full}
    \vspace{-8pt}
\end{table*}
\subsection{Stochastic Skeleton Modeling}\label{sec:skeleton}
To distill a compact skeleton, we model candidate selection stochastically over the dense initialization. Only degree-2 chain joints (one parent and one child) carry learnable Hard Concrete gates $z_n \sim \operatorname{HardCon}(x_n)$ (\cref{sec:hard}) scaling their single outgoing edge, whereas the root, junctions ($>2$ neighbors), and leaf nodes remain unpruned ($z_n = 1$) so gating never disables multiple branches at once.

We decompose each edge rotation $\mathbf{R_e}$ into its static mean $\langle \mathbf{R_e} \rangle_{P, T}$ over prompts and frames and its dynamic residual, gating only the residual:
\begin{equation} \label{eq:reparam_rotation_joint}
\mathbf{R'_e} = \langle \mathbf{R_e} \rangle_{P,T} + \mathbf{z} \odot \left( \mathbf{R_e} - \langle \mathbf{R_e} \rangle_{P,T} \right).
\end{equation}
When $z_n=0$, the joint is locked to its learned mean pose rather than snapped to zero, removing dynamic motion without destabilizing optimization; when $z_n=1$, full motion is preserved. Consequently, RfM retains motion-evidenced articulations while pruning unexcited chain joints, and the exported rig preserves the canonical rest pose of the input mesh.
\subsubsection{Sparsity-Inducing Regularization} We use the expected $L_0$ penalty in \cref{eq:hard_activation}~\cite{louizos2018learning} to ensure sparsity of joints. However, \citet{louizos2018learning} focus on the frequential sparsity of MLP connections, while our task also requires spatial sparsity. We thus propose a generalized sparsity regularization $L_\text{sparse}$ that encourages both frequential and spatial sparsity. Our proposed regularization is formulated as:
\begin{equation} \label{eq:generalized_sparse}
L_\text{sparse} = \frac{1}{N^2} \sum_{m=1}^{N} \sum_{n=1}^{N} H_{mn} S_{mn}=\frac{L_{0}}{N^2}+L_\text{spatial}.
\end{equation}
The symmetric interaction matrix $\mathbf{H} \in \mathbb{R}^{N \times N}$ is defined by the geometric mean of joint activation probabilities:
\begin{equation} \label{eq:interaction_matrix}
H_{mn} = \sqrt{P(z_m \neq 0) \cdot P(z_n \neq 0)}.
\end{equation}
Matrix $\mathbf{S} \in \mathbb{R}^{N \times N}$ has entries $S_{mn} = \exp(-d_{mn}^2 / r^2)$ measuring proximity of joints $m$ and $n$ at distance $d_{mn}$ under radius $r$, with $S_{mm} = 1$. Its diagonal sum $\sum_{m=1}^{N} H_{mm} S_{mm} = \sum_{m=1}^{N} P(z_m \neq 0) = L_0$ recovers the frequential $L_0$ penalty in \cref{eq:hard_activation}, while the off-diagonal sum $L_\text{spatial}$ penalizes co-activation of nearby joints ($S_{mn}$ large) to promote spatially distributed joints.
\subsubsection{Symmetry Regularization} 
\label{sec:sym}
For meshes with bilateral symmetry across the sagittal plane defined by the canonical facing direction, we mirror the dense skeleton across that plane and pair each gated joint $n$ with its nearest mirrored neighbor $M(n)$, penalizing differences in their Hard Concrete logits:
\begin{equation} \label{eq:sym_reg}
L_\text{sym} = \frac{1}{N} \sum_{n =1}^N \left( x_n - x_{M(n)} \right)^2.
\end{equation}
Crucially, $L_\text{sym}$ ties only gate logits—never joint positions or rotations $\mathbf{R_e}$—so paired limbs still move independently. For unposed or geometrically asymmetric meshes without a mirror plane (e.g., asymmetric armor), we omit $L_\text{sym}$ and instead augment SDS by horizontally flipping rendered videos.

Overall, after $N_\text{warmup}$ iterations without $L_\text{sparse}$, we optimize the full objective for $N_\text{refine}$ iterations:
\begin{align}\label{eq:total}
    L_\text{total}=&L_\text{SDS}+w_\text{smooth}L_\text{smooth}+w_\text{sym}L_\text{sym}+w_\text{ground}L_\text{ground}\notag\\
    &+w_\text{gravity}L_\text{gravity}+w_\text{crossing}L_\text{crossing}+w_\text{sparse}L_\text{sparse}.
\end{align}

\subsubsection{Skeleton Postprocessing}\label{sec:postprocess} After optimization, we prune degree-2 joints with $x_n < 0$. Because $\gamma + \zeta = 1$ gives $\Pr(z_n > 0.5) = \operatorname{Sigmoid}(x_n)$, thresholding at $x_n = 0$ is a parameter-free rule keeping joints whose median gate is at least $0.5$ (rather than $\Pr(z_n > 0) = 0.5$ at $x_n \approx -2.4$). Remaining nearby active joints are clustered with DBSCAN, and adjacent junctions within $d_\text{junction}$ are merged to their mean position. Because inactive joints along an unbranched segment move rigidly with their parent active joint, summing their dense RBF weights yields the sparse bone's skinning weight while preserving smooth local deformation.
\section{Experiments}
\begin{figure*}[t]
    \centering
    \includegraphics[width=\linewidth]{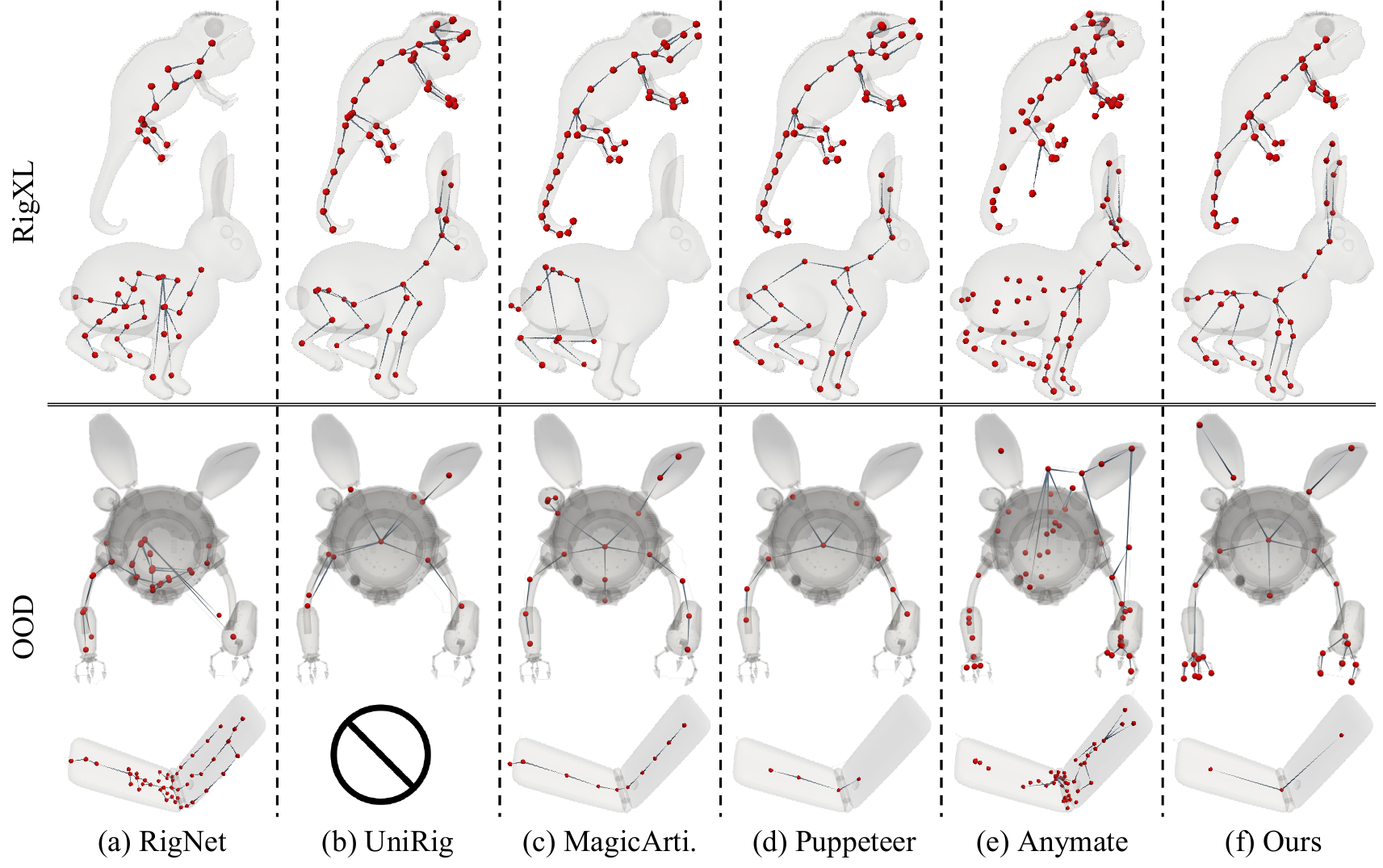}
    \vspace{-4pt}
    \caption{\textbf{Qualitative comparison with baseline methods.} The top two rows show rigging results on RigXL meshes, and the bottom two rows illustrate robustness on Out-of-Distribution (OOD) assets compared with supervised baselines. Additional comparisons are shown in the supplementary material.}
    \label{fig:qual}
    \vspace{-8pt}
\end{figure*}
\begin{table*}[t]
    \centering
    {\small\setlength{\tabcolsep}{10pt}\begin{tabular}{@{}lcccccc@{}}
\toprule
Metric & RigNet & UniRig & MagicArti. & Puppeteer & AnyMate & Ours \\
\midrule
Completeness $\uparrow$ & 2.69 & 2.73 & 3.45 & 3.32 & \underline{3.54} & \textbf{3.97} \\
Conciseness $\uparrow$ & 2.53 & 3.23 & 3.27 & \underline{3.58} & 1.84 & \textbf{4.13} \\
Correctness $\uparrow$ & 2.50 & 2.89 & 3.24 & \underline{3.48} & 1.90 & \textbf{4.15} \\
\bottomrule
\end{tabular}
}
    \caption{\textbf{User study result on OOD data.} The \textbf{optimal} and \underline{suboptimal} methods of each metric are highlighted.}
    \label{tab:quan_ood}
    \vspace{-8pt}
\end{table*}
\subsection{Implementation and Prompts}
We use frozen ModelScope T2V~\cite{wang2023modelscope} as the video prior and run all experiments on a single 40GB A100 GPU. For each mesh, GPT-o3 receives one static rendering and a single fixed, untuned instruction to generate $P \le 2$ motion probes covering major functional part groups (supplement \cref{sec:supp_prompts}). Returned sentences are used directly as SDS prompts sharing skeleton and skinning parameters across separate motion sequences. Because gating retains motion-evidenced joints, an articulation that no prompt or induced secondary motion excites is pruned; adding a prompt is the direct remedy.
\subsection{Main Results}
\noindent\textbf{Dataset and Baselines.}
Our evaluation spans 44 meshes—24 sampled across RigXL~\cite{zhang2025unirig} categories (``biped'', ``quadruped'', ``bird \& flyer'', ``static'', and ``water creature'') and 20 Out-of-Distribution (OOD) Sketchfab meshes published after all supervised baselines to prevent data leakage—exceeding recent video-SDS protocols such as AKD (29 meshes)~\cite{li2025articulated}. We compare against five supervised riggers—UniRig~\cite{zhang2025unirig} (trained on RigXL), RigNet~\cite{xu2020rignet}, Puppeteer~\cite{song2025puppeteer}, MagicArticulate~\cite{song2025magicarticulate}, and AnyMate~\cite{deng2025anymate}—and two data-free geometric methods, Pinocchio~\cite{baran2007automatic} and Mesh Contraction~\cite{au2008skeleton}, on humanoid RigXL meshes (as Pinocchio requires a humanoid template). Animations are compared against Puppeteer and AKD, and whole-rig drivability on unseen motions is evaluated on DeformingThings4D~\cite{li20214dcomplete} against UniRig and Puppeteer by identically optimizing joint rotations to fit ground-truth sequences (since GT skinning weights apply only to GT skeletons, whereas RfM predicts its own skeleton and weights).
\begin{table}[!tb]
    \centering
    {\small\begin{tabular}{@{}lccc@{}}
\toprule
Metric & Ours & Pinocchio & Mesh Contraction \\
\midrule
J2B $\downarrow$ & $\mathbf{3.53 \pm 0.14}$ & 4.98 & 4.99 \\
J2J $\downarrow$ & $\mathbf{6.24 \pm 0.23}$ & 7.38 & 7.19 \\
B2B $\downarrow$ & $\mathbf{3.79 \pm 0.11}$ & 4.66 & 5.04 \\
\bottomrule
\end{tabular}
}
    \caption{\textbf{Comparison with data-free geometric methods} on humanoid RigXL meshes ($\times 10^{-2}$; Ours: mean $\pm$ std over 3 seeds).}
    \label{tab:geo}
    \vspace{-8pt}
\end{table}

\noindent\textbf{Metrics \& Analysis.} We report J2B, J2J, and B2B Chamfer distances in \cref{tab:quan_full,tab:geo}. Because reference rigs in existing datasets often exhibit inconsistent conventions or missing parts (supplement \cref{fig:gt_flaw}), 18 blinded participants also rated completeness, conciseness, and anatomical correctness on a 1--5 Likert scale on both RigXL (\cref{tab:quan_full}) and OOD meshes (\cref{tab:quan_ood}). Following AKD~\cite{li2025articulated}, we measure Semantic Adherence (SA) and Physical Commonsense (PC) via VideoPhy~\cite{bansal2024videophy}, and report Chamfer Distance (CD) and Mean Absolute Error (MAE) on DeformingThings4D (\cref{tab:tab_skinning}).
\begin{table}[!tb]
    \centering
    {\small\begin{tabular}{@{}lccc@{}}
\toprule
Metric & Ours & UniRig & Puppeteer \\
\midrule
CD $\downarrow$ & $\mathbf{1.52 \pm 0.11}$ & $1.86 \pm 0.18$ & $1.69 \pm 0.14$ \\
MAE $\downarrow$ & $\mathbf{1.17 \pm 0.06}$ & $1.29 \pm 0.09$ & $1.25 \pm 0.12$ \\
\bottomrule
\end{tabular}
}
    \caption{\textbf{Whole-rig novel-motion reconstruction on DeformingThings4D} ($\times 10^{-2}$; mean $\pm$ std over 3 optimization seeds).}
    \label{tab:tab_skinning}
    \vspace{-8pt}
\end{table}

\begin{figure*}[t]
    \centering
    \includegraphics[width=0.90\linewidth]{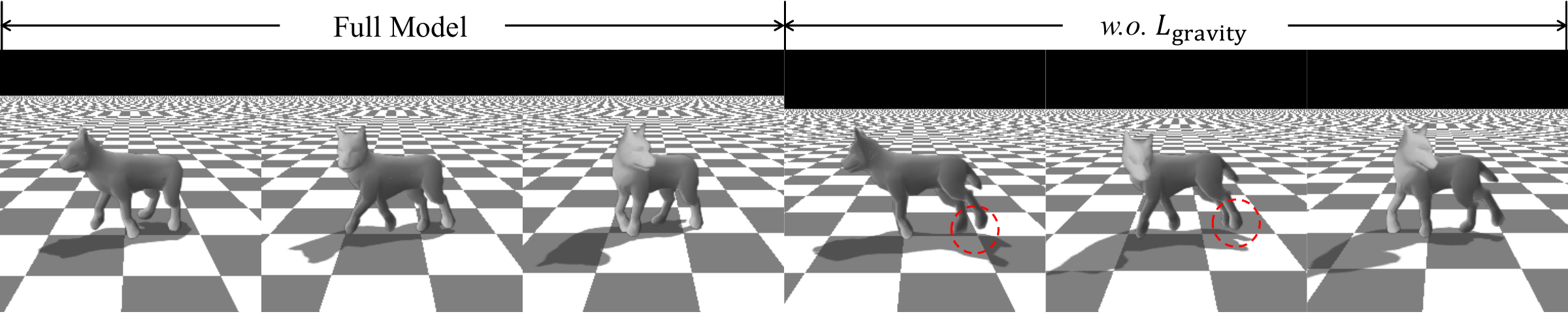}
    \vspace{-4pt}
    \caption{\textbf{Ablation study on $L_\text{gravity}$.} Rows show separately optimized sequences at matching gait phases (equal frame indices do not correspond across independent runs). Without $L_\text{gravity}$, both hind legs float simultaneously (red circles), which no walking gait allows, whereas $L_\text{gravity}$ maintains plausible ground contact.}
    \label{fig:gravity}
    \vspace{-8pt}
\end{figure*}
\begin{table}[!tb]
    \centering
    {\small\begin{tabular}{@{}lccc@{}}
\toprule
Metric & Ours & Puppeteer & AKD \\
\midrule
SA $\uparrow$ & \textbf{0.37} & 0.21 & 0.34 \\
PC $\uparrow$ & \textbf{0.84} & 0.55 & 0.79 \\
Time per sample $\downarrow$ & \textbf{1 h} & \textbf{1 h} & 25 h \\
\bottomrule
\end{tabular}
}
    \caption{\textbf{Animation quality and runtime per mesh} (A100 40GB). Runtime for Ours covers full rigging, skinning, and all prompt animations jointly.}
    \label{tab:t3}
    \vspace{-8pt}
\end{table}

\noindent\textbf{Rigging Comparison and Reproducibility.} In \cref{tab:quan_full}, UniRig is trained directly on RigXL; among methods not trained on RigXL, RfM is best on all three geometric metrics and still beats UniRig on J2B ($2.86$ vs.\ $2.96$). In user ratings, RfM leads in completeness ($4.11$) and correctness ($4.08$) and matches Puppeteer in conciseness ($3.99$ vs.\ $4.00$) on RigXL, while leading all criteria on OOD meshes (\cref{tab:quan_ood}, \cref{fig:qual}, and supplement \cref{fig:ood1,fig:ood2,fig:ood3}). Single-prompt animals still retain neck and tail joints via secondary locomotion SDS motion, yielding user-rated completeness of $4.33$ on one-prompt vs.\ $3.89$ on two-prompt RigXL subjects. Mean output joint counts on RigXL are $31.69$ (RfM), $31.52$ (Puppeteer), $35.66$ (RigNet), $35.86$ (UniRig), $36.10$ (MagicArticulate), and $43.31$ (AnyMate), confirming that RfM's gains on RigXL and unseen DeformingThings4D animations (\cref{tab:tab_skinning}) do not come from extra degrees of freedom. Similarly, fixing the humanoid rig discovered from walking and punching drives held-out squatting and hand-raising at SA/PC $0.44/0.77$ vs.\ $0.46/0.75$ on fitted motions (supplement \cref{sec:supp_prompts}). In \cref{tab:geo}, RfM also outperforms data-free Pinocchio and Mesh Contraction on all metrics. Over 5 random seeds across all 24 RigXL meshes, RfM's joint counts vary by $\pm 3$ before postprocessing and are identical afterward, with pairwise seed-to-seed J2J of $0.6\times 10^{-2}$ ($\sim 9\times$ below the $5.50\times 10^{-2}$ RfM-to-GT J2J).

\noindent\textbf{Animation and Speed Comparison.} In \cref{tab:t3}, RfM outperforms AKD on SA and PC via its physical plausibility regularizations, and surpasses Puppeteer, whose single-view video guidance is vulnerable to occlusion. One sample ($1\text{ h}$ average per mesh) covers dense initialization, skinning, distillation, and all $P$ prompt animations jointly—matching Puppeteer and $25\times$ faster than AKD, whereas feed-forward riggers output no animation. Sampling one prompt per step scales warmup linearly in $P$ ($2000P + 3000$ steps, $P \le 2$).

\subsection{Ablation Studies}
We ablate our gating, prompt, symmetry, spatial-sparsity, and physical-plausibility designs below (further ablations in the supplement).
\begin{table}[!tb]
    \centering
    {\small\setlength{\tabcolsep}{3pt}\begin{tabular}{@{}lcccccc@{}}
\toprule
Metric & Ours & \textit{w.o.} $L_\text{sym}$ & $L_1$ & Walk & Punch & Unposed \\
\midrule
J2B $\downarrow$ & $\mathbf{3.53 \pm 0.14}$ & 3.92 & 10.36 & 4.54 & 6.22 & 3.68 \\
\bottomrule
\end{tabular}
}
    \caption{\textbf{Core mechanism ablations on humanoid RigXL meshes} (J2B $\times 10^{-2}$; Ours: mean $\pm$ std over 3 seeds).}
    \label{tab:rig_ablation}
    \vspace{-8pt}
\end{table}

\noindent\textbf{Core Rigging Mechanisms.} \cref{tab:rig_ablation} shows that replacing Hard Concrete gates and expected $L_0$ with $L_1$ regularization degrades J2B from $3.53$ to $10.36$ ($\times 10^{-2}$) by coupling motion amplitude to sparsification. Using a single prompt (\textit{Walk} $4.54$, \textit{Punch} $6.22$) leaves unexcited limbs under-articulated, removing $L_\text{sym}$ worsens J2B to $3.92$, and starting from unposed meshes with video flipping ($3.68$) remains comparable to canonical inputs.
\begin{figure}[!tb]
    \centering
    \includegraphics[width=0.82\linewidth]{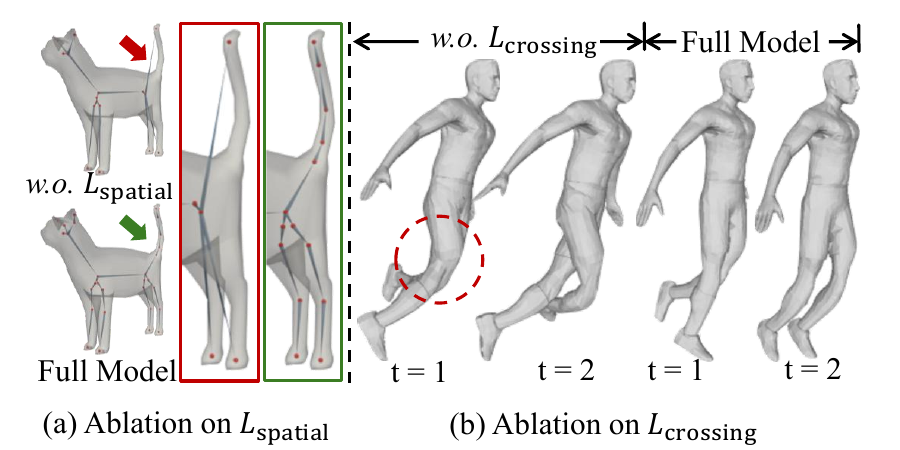}
    \vspace{-4pt}
    \caption{\textbf{Qualitative ablation study on (a) $L_\text{spatial}$ and (b) $L_\text{crossing}$.} $L_\text{spatial}$ preserves key joint articulations during sparsification (a), while $L_\text{crossing}$ prevents limb self-intersection circled in red (b).}
    \label{fig:sparsity_and_crossing_ablation}
    \vspace{-8pt}
\end{figure}
\begin{table}[!tb]
    \centering
    {\small\begin{tabular}{@{}lccc@{}}
\toprule
Metric & Full Model & \textit{w.o.} $L_\text{gravity}$ & \textit{w.o.} $L_\text{crossing}$ \\
\midrule
SA $\uparrow$ & \textbf{0.37} & 0.31 & 0.28 \\
PC $\uparrow$ & \textbf{0.84} & 0.82 & 0.79 \\
\bottomrule
\end{tabular}
}
    \caption{\textbf{Quantitative ablation study on $L_\text{gravity}$ and $L_\text{crossing}$} on RigXL subset using VideoPhy metrics.}
    \label{tab:gravity_crossing_ablation}
    \vspace{-8pt}
\end{table}

\noindent\textbf{Spatial Sparsity, Self-Intersection, and Gravity.}
$L_\text{spatial}$ eliminates redundant joint clusters without suppressing subtle articulations such as the knee (\cref{fig:sparsity_and_crossing_ablation}(a)). Removing $L_\text{crossing}$ causes limb pass-through under ambiguous video-prior supervision (\cref{fig:sparsity_and_crossing_ablation}(b)) and lowers SA/PC (\cref{tab:gravity_crossing_ablation}). Removing $L_\text{gravity}$ degrades ground contact, causing simultaneous hind-leg floating (\cref{fig:gravity}) and lower SA/PC (\cref{tab:gravity_crossing_ablation}).
\section{Conclusion}
\label{sec:conclusion}
We presented RfM, a zero-shot framework distilling motion priors from a pretrained video diffusion model to rig and animate a static 3D mesh without rigged 3D training data, avoiding dataset biases and generalizing to OOD assets.

\noindent\textbf{Limitations.}
First, RfM only prunes and merges joints from the dense medial initialization and cannot add missed branches or separate fused parts. Second, it recovers motion-evidenced articulations—joints unexcited by VLM prompts or the video prior are pruned unless another prompt is added—and inherits prior motion biases. Third, video-SDS optimization requires $\sim$1 h per mesh on an A100 GPU.
\clearpage
\bibliography{main}

\begin{thebibliography}{51}
\providecommand{\natexlab}[1]{#1}

\bibitem[{Au et~al.(2008)Au, Tai, Chu, Cohen-Or, and Lee}]{au2008skeleton}
Au, O. K.-C.; Tai, C.-L.; Chu, H.-K.; Cohen-Or, D.; and Lee, T.-Y. 2008.
\newblock Skeleton Extraction by Mesh Contraction.
\newblock \emph{ACM TOG}, 27(3): 1--10.

\bibitem[{Bae et~al.(2022)Bae, Jang, Min, Choi, and Kim}]{bae2022neural}
Bae, J.; Jang, H.; Min, C.-H.; Choi, H.; and Kim, Y.~M. 2022.
\newblock Neural Marionette: Unsupervised Learning of Motion Skeleton and
  Latent Dynamics from Volumetric Video.
\newblock In \emph{AAAI}, volume~36, 86--94.

\bibitem[{Bahmani et~al.(2024)Bahmani, Skorokhodov, Rong, Wetzstein, Guibas,
  Wonka, Tulyakov, Park, Tagliasacchi, and Lindell}]{bahmani20244dfy}
Bahmani, S.; Skorokhodov, I.; Rong, V.; Wetzstein, G.; Guibas, L.; Wonka, P.;
  Tulyakov, S.; Park, J.~J.; Tagliasacchi, A.; and Lindell, D.~B. 2024.
\newblock {4D-fy}: Text-to-{4D} Generation Using Hybrid Score Distillation
  Sampling.
\newblock In \emph{CVPR}, 7996--8006.

\bibitem[{Bansal et~al.(2025)Bansal, Lin, Xie, Zong, Yarom, Bitton, Jiang, Sun,
  Chang, and Grover}]{bansal2024videophy}
Bansal, H.; Lin, Z.; Xie, T.; Zong, Z.; Yarom, M.; Bitton, Y.; Jiang, C.; Sun,
  Y.; Chang, K.-W.; and Grover, A. 2025.
\newblock {VideoPhy}: Evaluating Physical Commonsense for Video Generation.
\newblock In \emph{ICLR}.

\bibitem[{Baran and Popovi{\'c}(2007)}]{baran2007automatic}
Baran, I.; and Popovi{\'c}, J. 2007.
\newblock Automatic Rigging and Animation of {3D} Characters.
\newblock \emph{ACM TOG}, 26(3): 72--es.

\bibitem[{Blattmann et~al.(2023)Blattmann, Dockhorn, Kulal, Mendelevitch,
  Kilian, Lorenz, Levi, English, Voleti, Letts et~al.}]{blattmann2023stable}
Blattmann, A.; Dockhorn, T.; Kulal, S.; Mendelevitch, D.; Kilian, M.; Lorenz,
  D.; Levi, Y.; English, Z.; Voleti, V.; Letts, A.; et~al. 2023.
\newblock Stable Video Diffusion: Scaling Latent Video Diffusion Models to
  Large Datasets.
\newblock \emph{arXiv preprint arXiv:2311.15127}.

\bibitem[{Deitke et~al.(2023{\natexlab{a}})Deitke, Liu, Wallingford, Ngo,
  Michel, Kusupati, Fan, Laforte, Voleti, Gadre et~al.}]{deitke2023objaverse2}
Deitke, M.; Liu, R.; Wallingford, M.; Ngo, H.; Michel, O.; Kusupati, A.; Fan,
  A.; Laforte, C.; Voleti, V.; Gadre, S.~Y.; et~al. 2023{\natexlab{a}}.
\newblock {Objaverse-XL}: A Universe of {10M+} {3D} Objects.
\newblock \emph{NeurIPS}, 36: 35799--35813.

\bibitem[{Deitke et~al.(2023{\natexlab{b}})Deitke, Schwenk, Salvador, Weihs,
  Michel, VanderBilt, Schmidt, Ehsani, Kembhavi, and
  Farhadi}]{deitke2023objaverse1}
Deitke, M.; Schwenk, D.; Salvador, J.; Weihs, L.; Michel, O.; VanderBilt, E.;
  Schmidt, L.; Ehsani, K.; Kembhavi, A.; and Farhadi, A. 2023{\natexlab{b}}.
\newblock {Objaverse}: A Universe of Annotated {3D} Objects.
\newblock In \emph{CVPR}, 13142--13153.

\bibitem[{Deng et~al.(2025)Deng, Zhang, Geng, Wu, and Wu}]{deng2025anymate}
Deng, Y.; Zhang, Y.; Geng, C.; Wu, S.; and Wu, J. 2025.
\newblock {Anymate}: A Dataset and Baselines for Learning {3D} Object Rigging.
\newblock In \emph{SIGGRAPH}, 1--10.

\bibitem[{Guo et~al.(2025)Guo, Xiang, Ma, Zhou, Li, and Zhang}]{guo2025make}
Guo, Z.; Xiang, J.; Ma, K.; Zhou, W.; Li, H.; and Zhang, R. 2025.
\newblock {Make-It-Animatable}: An Efficient Framework for Authoring
  Animation-Ready {3D} Characters.
\newblock In \emph{CVPR}, 10783--10792.

\bibitem[{Ho et~al.(2022)Ho, Salimans, Gritsenko, Chan, Norouzi, and
  Fleet}]{ho2022video}
Ho, J.; Salimans, T.; Gritsenko, A.; Chan, W.; Norouzi, M.; and Fleet, D.~J.
  2022.
\newblock Video Diffusion Models.
\newblock \emph{NeurIPS}, 35: 8633--8646.

\bibitem[{Holden, Saito, and Komura(2015)}]{holden2015learning}
Holden, D.; Saito, J.; and Komura, T. 2015.
\newblock Learning an Inverse Rig Mapping for Character Animation.
\newblock In \emph{SIGGRAPH}, 165--173.

\bibitem[{Huang et~al.(2025)Huang, Mitra, Jeong, Yoon, and
  Ceylan}]{huang2025jog3r}
Huang, C.-H.~P.; Mitra, N.; Jeong, H.; Yoon, J.~S.; and Ceylan, D. 2025.
\newblock {JOG3R}: Towards {3D}-Consistent Video Generators.
\newblock In \emph{BMVC}.

\bibitem[{Huang et~al.(2009)Huang, Wicke, Adams, and Guibas}]{huang2009shape}
Huang, Q.; Wicke, M.; Adams, B.; and Guibas, L. 2009.
\newblock Shape Decomposition Using Modal Analysis.
\newblock \emph{Comput. Graph. Forum}, 28(2): 407--417.

\bibitem[{Katz and Tal(2003)}]{katz2003hierarchical}
Katz, S.; and Tal, A. 2003.
\newblock Hierarchical Mesh Decomposition Using Fuzzy Clustering and Cuts.
\newblock \emph{ACM TOG}, 22(3): 954--961.

\bibitem[{Kerbl et~al.(2023)Kerbl, Kopanas, Leimkuehler, and
  Drettakis}]{kerbl20233d}
Kerbl, B.; Kopanas, G.; Leimkuehler, T.; and Drettakis, G. 2023.
\newblock {3D} {Gaussian} Splatting for Real-Time Radiance Field Rendering.
\newblock \emph{ACM TOG}, 42(4): 1--14.

\bibitem[{Lee, Kashyap, and Chu(1994)}]{lee1994building}
Lee, T.-C.; Kashyap, R.~L.; and Chu, C.-N. 1994.
\newblock Building Skeleton Models via {3-D} Medial Surface Axis Thinning
  Algorithms.
\newblock \emph{{CVGIP}: Graphical Models and Image Processing}, 56(6):
  462--478.

\bibitem[{Li et~al.(2025)Li, Ma, Lin, Chen, Jiang, Liu, and
  Xiang}]{li2025articulated}
Li, X.; Ma, Q.; Lin, T.-Y.; Chen, Y.; Jiang, C.; Liu, M.-Y.; and Xiang, D.
  2025.
\newblock Articulated Kinematics Distillation from Video Diffusion Models.
\newblock In \emph{CVPR}, 17571--17581.

\bibitem[{Li et~al.(2021)Li, Takehara, Taketomi, Zheng, and
  Nie{\ss}ner}]{li20214dcomplete}
Li, Y.; Takehara, H.; Taketomi, T.; Zheng, B.; and Nie{\ss}ner, M. 2021.
\newblock {4DComplete}: Non-Rigid Motion Estimation Beyond the Observable
  Surface.
\newblock In \emph{ICCV}, 12706--12716.

\bibitem[{Li et~al.(2024)Li, Zheng, Wang, and Liu}]{li2024animatable}
Li, Z.; Zheng, Z.; Wang, L.; and Liu, Y. 2024.
\newblock Animatable {Gaussians}: Learning Pose-Dependent {Gaussian} Maps for
  High-Fidelity Human Avatar Modeling.
\newblock In \emph{CVPR}, 19711--19722.

\bibitem[{Lin et~al.(2025)Lin, Lin, Xu, and Mu}]{lin2025omniphysgs}
Lin, Y.; Lin, C.; Xu, J.; and Mu, Y. 2025.
\newblock {OmniPhysGS}: {3D} Constitutive {Gaussians} for General Physics-Based
  Dynamics Generation.
\newblock In \emph{ICLR}.

\bibitem[{Ling et~al.(2024)Ling, Kim, Torralba, Fidler, and
  Kreis}]{ling2024align}
Ling, H.; Kim, S.~W.; Torralba, A.; Fidler, S.; and Kreis, K. 2024.
\newblock Align Your {Gaussians}: Text-to-{4D} with Dynamic {3D} {Gaussians}
  and Composed Diffusion Models.
\newblock In \emph{CVPR}, 8576--8588.

\bibitem[{Liu, Su, and Wang(2025)}]{liudynamic}
Liu, I.; Su, H.; and Wang, X. 2025.
\newblock Dynamic {Gaussians} Mesh: Consistent Mesh Reconstruction from Dynamic
  Scenes.
\newblock In \emph{ICLR}.

\bibitem[{Liu et~al.(2025)Liu, Xu, Yifan, Tan, Xu, Wang, Su, and
  Shi}]{liu2025riganything}
Liu, I.; Xu, Z.; Yifan, W.; Tan, H.; Xu, Z.; Wang, X.; Su, H.; and Shi, Z.
  2025.
\newblock {RigAnything}: Template-Free Autoregressive Rigging for Diverse {3D}
  Assets.
\newblock \emph{ACM TOG}, 44(4): 1--12.

\bibitem[{Liu et~al.(2019{\natexlab{a}})Liu, Zheng, Tang, Yuan, Fan, and
  Zhou}]{liu2019neuroskinning}
Liu, L.; Zheng, Y.; Tang, D.; Yuan, Y.; Fan, C.; and Zhou, K.
  2019{\natexlab{a}}.
\newblock {NeuroSkinning}: Automatic Skin Binding for Production Characters
  with Deep Graph Networks.
\newblock \emph{ACM TOG}, 38(4): 1--12.

\bibitem[{Liu et~al.(2019{\natexlab{b}})Liu, Li, Chen, and Li}]{liu2019soft}
Liu, S.; Li, T.; Chen, W.; and Li, H. 2019{\natexlab{b}}.
\newblock Soft Rasterizer: A Differentiable Renderer for Image-Based {3D}
  Reasoning.
\newblock In \emph{ICCV}, 7708--7717.

\bibitem[{Louizos, Welling, and Kingma(2018)}]{louizos2018learning}
Louizos, C.; Welling, M.; and Kingma, D.~P. 2018.
\newblock Learning Sparse Neural Networks through {$L_0$} Regularization.
\newblock In \emph{ICLR}.

\bibitem[{Luiten et~al.(2024)Luiten, Kopanas, Leibe, and
  Ramanan}]{luiten2024dynamic}
Luiten, J.; Kopanas, G.; Leibe, B.; and Ramanan, D. 2024.
\newblock Dynamic {3D} {Gaussians}: Tracking by Persistent Dynamic View
  Synthesis.
\newblock In \emph{3DV}, 800--809.

\bibitem[{Ma and Zhang(2023)}]{ma2023tarig}
Ma, J.; and Zhang, D. 2023.
\newblock {TARig}: Adaptive Template-Aware Neural Rigging for Humanoid
  Characters.
\newblock \emph{Computers \& Graphics}, 114: 158--167.

\bibitem[{Mao et~al.(2025)Mao, Huang, Zhu, Sun, Zhang, and
  Lee}]{mao2025posecrafter}
Mao, Q.; Huang, T.; Zhu, Y.; Sun, J.; Zhang, Y.; and Lee, G.~H. 2025.
\newblock {PoseCrafter}: Extreme Pose Estimation with Hybrid Video Synthesis.
\newblock \emph{NeurIPS}, 38.

\bibitem[{Mildenhall et~al.(2020)Mildenhall, Srinivasan, Tancik, Barron,
  Ramamoorthi, and Ng}]{mildenhall2020nerf}
Mildenhall, B.; Srinivasan, P.~P.; Tancik, M.; Barron, J.~T.; Ramamoorthi, R.;
  and Ng, R. 2020.
\newblock {NeRF}: Representing Scenes as Neural Radiance Fields for View
  Synthesis.
\newblock In \emph{ECCV}, 405--421. Springer.

\bibitem[{Noguchi et~al.(2022)Noguchi, Iqbal, Tremblay, Harada, and
  Gallo}]{noguchi2022watch}
Noguchi, A.; Iqbal, U.; Tremblay, J.; Harada, T.; and Gallo, O. 2022.
\newblock Watch It Move: Unsupervised Discovery of {3D} Joints for Re-Posing of
  Articulated Objects.
\newblock In \emph{CVPR}, 3430--3439.

\bibitem[{Peng et~al.(2024)Peng, Zhang, Guo, Cao, and
  Hu}]{peng2024charactergen}
Peng, H.-Y.; Zhang, J.-P.; Guo, M.-H.; Cao, Y.-P.; and Hu, S.-M. 2024.
\newblock {CharacterGen}: Efficient {3D} Character Generation from Single
  Images with Multi-View Pose Canonicalization.
\newblock \emph{ACM TOG}, 43(4): 1--13.

\bibitem[{Peng et~al.(2021)Peng, Jiang, Liao, Niemeyer, Pollefeys, and
  Geiger}]{peng2021shape}
Peng, S.; Jiang, C.; Liao, Y.; Niemeyer, M.; Pollefeys, M.; and Geiger, A.
  2021.
\newblock Shape as Points: A Differentiable {Poisson} Solver.
\newblock \emph{NeurIPS}, 34: 13032--13044.

\bibitem[{Poole et~al.(2023)Poole, Jain, Barron, and
  Mildenhall}]{poole2023dreamfusion}
Poole, B.; Jain, A.; Barron, J.~T.; and Mildenhall, B. 2023.
\newblock {DreamFusion}: Text-to-{3D} Using {2D} Diffusion.
\newblock In \emph{ICLR}.

\bibitem[{Prim(1957)}]{prim1957shortest}
Prim, R.~C. 1957.
\newblock Shortest Connection Networks and Some Generalizations.
\newblock \emph{The Bell System Technical Journal}, 36(6): 1389--1401.

\bibitem[{Song et~al.(2025{\natexlab{a}})Song, Li, Yang, Xu, Wei, Liu, Feng,
  Lin, and Zhang}]{song2025puppeteer}
Song, C.; Li, X.; Yang, F.; Xu, Z.; Wei, J.; Liu, F.; Feng, J.; Lin, G.; and
  Zhang, J. 2025{\natexlab{a}}.
\newblock {Puppeteer}: Rig and Animate Your {3D} Models.
\newblock In \emph{NeurIPS}.

\bibitem[{Song et~al.(2025{\natexlab{b}})Song, Zhang, Li, Yang, Chen, Xu, Liew,
  Guo, Liu, Feng et~al.}]{song2025magicarticulate}
Song, C.; Zhang, J.; Li, X.; Yang, F.; Chen, Y.; Xu, Z.; Liew, J.~H.; Guo, X.;
  Liu, F.; Feng, J.; et~al. 2025{\natexlab{b}}.
\newblock {MagicArticulate}: Make Your {3D} Models Articulation-Ready.
\newblock In \emph{CVPR}, 15998--16007.

\bibitem[{Tagliasacchi, Zhang, and Cohen-Or(2009)}]{tagliasacchi2009curve}
Tagliasacchi, A.; Zhang, H.; and Cohen-Or, D. 2009.
\newblock Curve Skeleton Extraction from Incomplete Point Cloud.
\newblock \emph{ACM TOG}, 28(3): 1--9.

\bibitem[{Wade(2000)}]{wade2000automated}
Wade, L. 2000.
\newblock \emph{Automated Generation of Control Skeletons for Use in
  Animation}.
\newblock The Ohio State University.

\bibitem[{Wang et~al.(2023)Wang, Yuan, Chen, Zhang, Wang, and
  Zhang}]{wang2023modelscope}
Wang, J.; Yuan, H.; Chen, D.; Zhang, Y.; Wang, X.; and Zhang, S. 2023.
\newblock {ModelScope} Text-to-Video Technical Report.
\newblock \emph{arXiv preprint arXiv:2308.06571}.

\bibitem[{Wang et~al.(2024)Wang, Mao, Lu, and Li}]{wang2024towards}
Wang, R.; Mao, W.; Lu, C.; and Li, H. 2024.
\newblock Towards High-Quality {3D} Motion Transfer with Realistic Apparel
  Animation.
\newblock In \emph{ECCV}, 35--51.

\bibitem[{Xu et~al.(2020)Xu, Zhou, Kalogerakis, Landreth, and
  Singh}]{xu2020rignet}
Xu, Z.; Zhou, Y.; Kalogerakis, E.; Landreth, C.; and Singh, K. 2020.
\newblock {RigNet}: Neural Rigging for Articulated Characters.
\newblock \emph{ACM TOG}, 39(4): 1--14.

\bibitem[{Yan, Letscher, and Ju(2018)}]{yan2018voxel}
Yan, Y.; Letscher, D.; and Ju, T. 2018.
\newblock Voxel Cores: Efficient, Robust, and Provably Good Approximation of
  {3D} Medial Axes.
\newblock \emph{ACM TOG}, 37(4): 1--13.

\bibitem[{Yang et~al.(2021)Yang, Sun, Jampani, Vlasic, Cole, Liu, and
  Ramanan}]{yang2021viser}
Yang, G.; Sun, D.; Jampani, V.; Vlasic, D.; Cole, F.; Liu, C.; and Ramanan, D.
  2021.
\newblock {ViSER}: Video-Specific Surface Embeddings for Articulated {3D} Shape
  Reconstruction.
\newblock \emph{NeurIPS}, 34: 10845--10858.

\bibitem[{Yang et~al.(2022)Yang, Vo, Neverova, Ramanan, Vedaldi, and
  Joo}]{yang2022banmo}
Yang, G.; Vo, M.; Neverova, N.; Ramanan, D.; Vedaldi, A.; and Joo, H. 2022.
\newblock {BANMo}: Building Animatable {3D} Neural Models from Many Casual
  Videos.
\newblock In \emph{CVPR}, 2863--2873.

\bibitem[{Yang et~al.(2024)Yang, Gao, Zhou, Jiao, Zhang, and
  Jin}]{yang2024deformable}
Yang, Z.; Gao, X.; Zhou, W.; Jiao, S.; Zhang, Y.; and Jin, X. 2024.
\newblock Deformable {3D} {Gaussians} for High-Fidelity Monocular Dynamic Scene
  Reconstruction.
\newblock In \emph{CVPR}, 20331--20341.

\bibitem[{Yao, Deng, and Hou(2025)}]{yao2025riggs}
Yao, Y.; Deng, Z.; and Hou, J. 2025.
\newblock {RigGS}: Rigging of {3D} {Gaussians} for Modeling Articulated Objects
  in Videos.
\newblock In \emph{CVPR}, 5592--5601.

\bibitem[{Yoon et~al.(2026)Yoon, Cho, Ha, Kim, and Yoon}]{yoon2026expose}
Yoon, Y.; Cho, W.; Ha, H.; Kim, S.; and Yoon, K.-J. 2026.
\newblock {ExPose}: Reinforcing Video Generation Models for Extreme Pose
  Estimation.
\newblock In \emph{CVPR}.

\bibitem[{Zhang et~al.(2025{\natexlab{a}})Zhang, Yao, Donn{\'e}, Ahuja, and
  Jampani}]{zhang2025stable}
Zhang, H.~H.; Yao, C.-H.; Donn{\'e}, S.; Ahuja, N.; and Jampani, V.
  2025{\natexlab{a}}.
\newblock Stable Part Diffusion {4D}: Multi-View {RGB} and Kinematic Parts
  Video Generation.
\newblock \emph{NeurIPS}, 38.

\bibitem[{Zhang et~al.(2025{\natexlab{b}})Zhang, Pu, Guo, Cao, and
  Hu}]{zhang2025unirig}
Zhang, J.-P.; Pu, C.-F.; Guo, M.-H.; Cao, Y.-P.; and Hu, S.-M.
  2025{\natexlab{b}}.
\newblock One Model to Rig Them All: Diverse Skeleton Rigging with {UniRig}.
\newblock \emph{ACM TOG}, 44(4): 1--18.

\end{thebibliography}

\twocolumn[
\begin{center}
{\LARGE\bf Supplementary Material\par}
\vspace{1.5em}
\end{center}
]
\setcounter{section}{0}
\renewcommand\thesection{\Alph{section}}
\setcounter{figure}{0}
\setcounter{table}{0}
\setcounter{equation}{0}
\renewcommand{\thefigure}{S\arabic{figure}}
\renewcommand{\thetable}{S\arabic{table}}
\renewcommand{\theequation}{S\arabic{equation}}
The supplementary material details the fixed normal-based rendering, video-SDS and Hard Concrete formulations, self-intersection regularization, automatic prompt generation and held-out-motion evaluation, robustness and ablation studies, comparisons with geometry-based methods, the user-study protocol, implementation and hyperparameter settings, and additional quantitative and qualitative results.

\section{Fixed Normal-Based Rendering}

We use a deterministic normal-derived grayscale rendering to provide
surface-orientation cues to the video diffusion model. We sample Gaussian
centers on the mesh surface and associate each Gaussian with the
interpolated unit surface normal
$\mathbf{n}_i=[n_{ix},n_{iy},n_{iz}]^T$ at its sampled location. Its grayscale value is initialized as
\begin{equation}
s_i = \frac{n_{ix}+n_{iy}+n_{iz}}{3},
\qquad
\mathbf{c}_i = (0.5s_i+0.5)\mathbf{1},
\end{equation}
where $\mathbf{1}$ is a 3D vector of ones.

This deterministic mapping produces a neutral surface-orientation cue
similar to viewport shading. It is computed once in the canonical pose and held fixed during skeleton optimization. Gaussian scale, orientation, opacity, and color are not updated by the SDS loss; Gaussian positions move only according to the optimized LBS/FK deformation.

\section{Additional Preliminaries}

\subsection{Video SDS Details}

The epsilon-prediction model used by video SDS reconstructs the clean latent as
\begin{equation}
\label{eq:supp_clean_latent}
\hat{z}
=
\frac{
z_t-\sqrt{1-\alpha_t}\,
\epsilon_\theta(z_t,t,c)
}{
\sqrt{\alpha_t}
},
\end{equation}
where $z_t$ is the noised video latent, $\alpha_t$ is the diffusion noise schedule, and $c$ is the text condition. Substituting this reconstruction into \cref{eq:sds_gradient} produces the gradient used to optimize the rig. Gradients pass through the video encoder, the fixed normal-based renderer, forward kinematics, and linear blend skinning, while the video diffusion model remains frozen.

\subsection{Hard Concrete Density}

The construction in \cref{eq:hc2,eq:hc4} produces a mixed
distribution with a continuous component inside $(0,1)$ and point
masses at the endpoints. Let
\begin{equation}
    \tilde{s}_n = \gamma + (\zeta-\gamma)s_n
\end{equation}
denote the stretched Binary Concrete variable before clipping. For
$y\in(\gamma,\zeta)$, define
\begin{equation}
    a_n(y)
    =
    T\log\left(\frac{y-\gamma}{\zeta-y}\right)-x_n .
\end{equation}
The CDF of $\tilde{s}_n$ is
\begin{equation}
    \label{eq:supp_stretched_concrete_cdf}
    Q_s(y\mid x_n,T)
    =
    \operatorname{Sigmoid}\!\bigl(a_n(y)\bigr).
\end{equation}
Its PDF is
\begin{equation}
    \label{eq:supp_stretched_concrete_pdf}
    \begin{aligned}
    q_s(y\mid x_n,T)
    &=
    \frac{T(\zeta-\gamma)}
         {(y-\gamma)(\zeta-y)}
    \\
    &\quad {}\times
    Q_s(y\mid x_n,T)
    \bigl[1-Q_s(y\mid x_n,T)\bigr],
    \end{aligned}
\end{equation}
for $y\in(\gamma,\zeta)$.

After clipping $\tilde{s}_n$ to $z_n\in[0,1]$, the resulting Hard
Concrete distribution can be written as
\begin{equation}
    \label{eq:supp_hard_concrete_pdf}
    \begin{aligned}
    q_{z_n}(z)
    &=
    Q_s(0\mid x_n,T)\,\delta_0(z)
    \\
    &\quad {}
    +q_s(z\mid x_n,T)\,
      \mathbb{I}(0<z<1)
    \\
    &\quad {}
    +\bigl[1-Q_s(1\mid x_n,T)\bigr]
      \delta_1(z),
    \end{aligned}
\end{equation}
where $\delta_0$ and $\delta_1$ denote point masses at zero and one,
respectively, and $\mathbb{I}(\cdot)$ is the indicator function.

The stretch parameters $\gamma$ and $\zeta$ permit samples to cross
both clipping boundaries, so a joint can be represented by an exact
zero or one while retaining a differentiable reparameterized sample
during optimization. In particular,
\begin{equation}
    \begin{aligned}
    \Pr(z_n\neq 0)
    &=
    1-Q_s(0\mid x_n,T)
    \\
    &=
    \operatorname{Sigmoid}\left(
        x_n
        -T\log\frac{-\gamma}{\zeta}
    \right),
    \end{aligned}
\end{equation}
which gives the expected $L_0$ penalty in
\cref{eq:hard_activation}.

\section{Self-Intersection Regularization}
\label{sec:self_inter}
\begin{figure}[t]
    \centering
    \includegraphics[width=\linewidth]{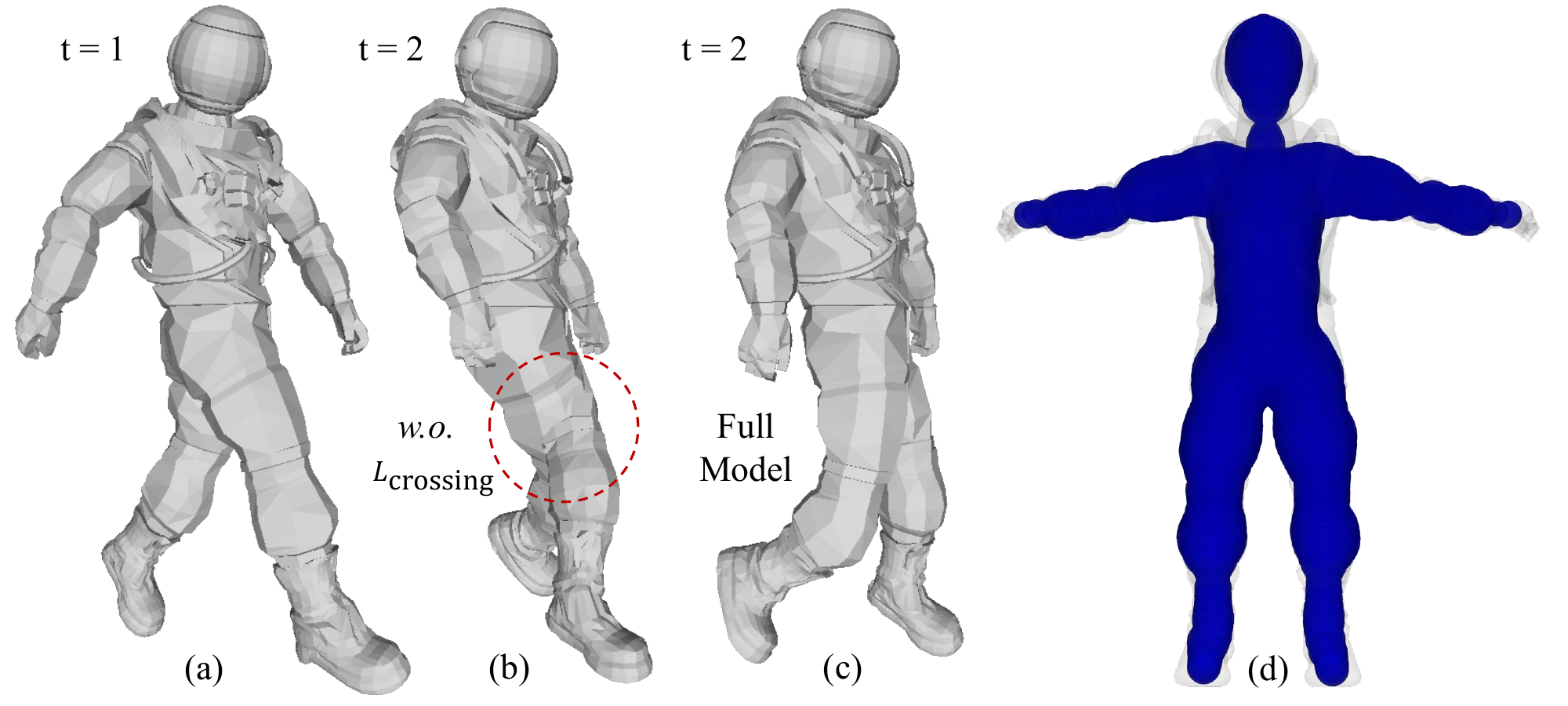}
    \caption{\textbf{Illustration of self-intersection proxy.} (a) The mesh at previous timestep. (b) The mesh at next timestep without self-intersection regularization. (c) The mesh at next timestep with self-intersection regularization. (d) The blue orbs centered on dense joints form a joint energy barrier for each mesh. A self-intersection loss will incur if the blue region intersects itself after deformation.}
    \label{fig:collision}
\end{figure}
As mentioned in \cref{sec:animation} of our paper, we introduced self-intersection regularization to prevent mesh self-intersection, which is quite common in generated videos of video diffusion models, not to mention in our SDS optimization case. Shown in \cref{fig:collision}, we have plotted the collision volume together with meshes. The blue orbs centering at dense skeleton joints form a good proxy to the object's actual volume. When a joint enters the blue orb region of another joint and they are not close neighbors on the skeleton, a penalty will incur to prevent self-intersection. This regularization conveniently re-utilized the dense joints in our stochastic skeleton mentioned in \cref{sec:skeleton} for a computationally efficient self-intersection regularization.

\section{Additional Ablation and Dataset Analysis}

All experiments in this section use humanoid meshes from the RigXL subset. They evaluate whether the discovered skeleton depends on particular prompts, random initialization, or the canonical input pose, and whether the proposed skeleton distillation preserves animation quality.

\subsection{Automatic Prompt Generation, Coverage, and
Held-Out Motions}
\label{sec:supp_prompts}
\begin{figure}[t]
    \centering
    \includegraphics[width=\linewidth]{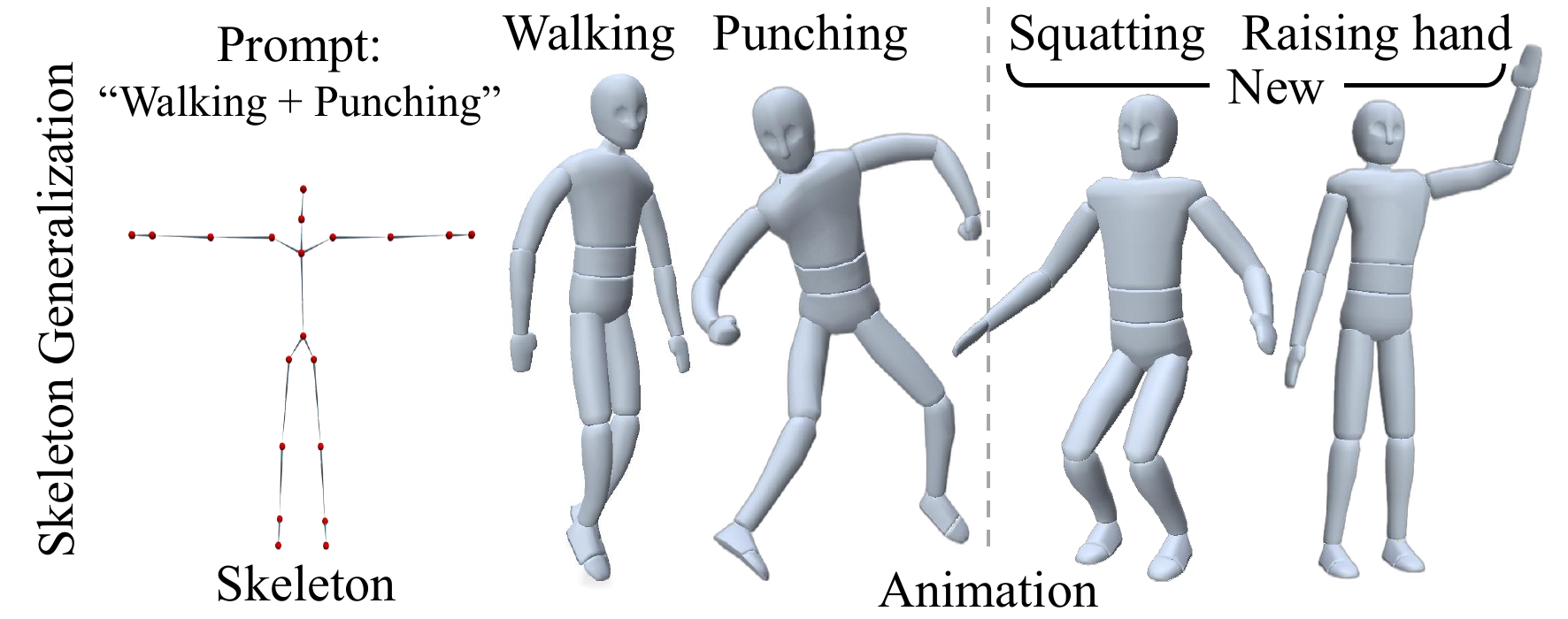}
    \caption{\textbf{Prompt coverage.} A skeleton discovered using walking and punching prompts supports held-out optimized motions, including squatting and raising the hands.}
    \label{fig:supp_prompt_robustness}
\end{figure}

For every evaluated mesh, we submit one static rendering and
the same fixed instruction to GPT-o3 before RfM optimization.
The VLM returns one or more newline-separated motion
sentences. Each line is used directly as one video-SDS text
condition, and the number of returned lines determines $P$.
The VLM receives no skeleton, skinning weights, animation,
baseline output, or downstream RfM result. We use the first
syntactically valid response and perform no semantic editing
or result-based prompt selection. The exact instruction,
query settings, and per-mesh outputs are
provided below.
Prompts act as motion probes that expose different articulated
degrees of freedom. For the humanoid ablation, the generated
motion probes are walking and punching, which respectively
excite lower- and upper-body articulation. As shown in~\cref{tab:rig_ablation} of the main paper, removing either generated probe increases J2B,
demonstrating that they provide complementary motion
evidence. After discovering a skeleton with both prompts, we keep that skeleton fixed and optimize held-out motions such as squatting and raising the hands by only optimizing the joint rotations. The ``Held-out'' column of \cref{tab:supp_animation_ablation} and \cref{fig:supp_prompt_robustness} show that the skeleton supports these motions.
We use the following instruction unchanged for every mesh:

\begin{quote}
\footnotesize
For each image, identify every distinct articulated character or object and output the smallest set of motion sentences that together significantly animate every major functional part group. Begin with the simplest natural and appropriate locomotion at a normal pace. Add one complementary motion whenever locomotion leaves a major functional group insufficiently animated. For paired appendages, choose a dynamic action that moves both members through a large range, preferably in an alternating and independent pattern. When several actions qualify, prefer an alternating forward-strike action over a one-sided gesture or a motion in which the paired appendages move together. Keep motions anatomically plausible and nonredundant. Each sentence must use exactly this structure: the <subject> is <verb in present- participle form>. Use a singular, category-level subject name that's shared for the same character or object across different sentences. Return only the motion sentences, one per line. Prefer the same verb for subjects of the same category.
\end{quote}
We show prompts used by each subject in RigXL subset in~\cref{tab:supp_prompts}.
\begin{table}[t]
    \centering
    {\small\begin{tabular}{@{}lcccc@{}}
\toprule
Metric & Final & Dense & Unposed & Held-out \\
\midrule
SA $\uparrow$ & 0.46 & 0.48 & 0.46 & 0.44 \\
PC $\uparrow$ & 0.75 & 0.72 & 0.73 & 0.77 \\
\bottomrule
\end{tabular}
}
    \caption{\textbf{Animation evaluation on humanoid RigXL meshes.} ``Final'' uses the distilled skeleton, ``Dense'' uses the dense candidate skeleton, ``Unposed'' starts from an unposed input, and ``Held-out'' optimizes new motions using the fixed skeleton discovered from walking and punching.}
    \label{tab:supp_animation_ablation}
\end{table}
\begin{table}[t]
    \centering
    {\small\begin{tabular}{@{}lll@{}}
\toprule
RigXL ID & Subject & Verb \\
\midrule
09757 & Figure & Running, Punching \\
09759 & Figure & Walking, Punching \\
09761 & Figure & Walking, Punching \\
09800 & Figure & Walking, Punching \\
09801 & Golem & Walking, Punching \\
09803 & Mannequin & Walking, Punching \\
09805 & Astronaut & Walking, Punching \\
09806 & Figure & Walking, Punching \\
12687 & Torso & Twisting \\
14204 & Dog & Walking \\
14207 & Wolf & Walking \\
14208 & Frog & Jumping \\
14212 & Cow & Walking \\
14213 & Chameleon & Crawling \\
14214 & Donkey & Walking \\
14215 & Rabbit & Hopping \\
14216 & Cat & Walking \\
14218 & Dinosaur & Walking \\
15162 & Creature & Swimming \\
15171 & Dragon & Walking, Flapping \\
15172 & Crane & Walking, Flapping \\
15176 & Creature & Walking, Flapping \\
16064 & Robot & Walking, Swinging \\
16363 & Dolphin & Swimming \\
\bottomrule
\end{tabular}
}
    \caption{\textbf{Prompts used for RigXL subset.}}
    \label{tab:supp_prompts}
\end{table}

\subsection{Skeleton Distillation, Gating, and Robustness}

\cref{tab:supp_animation_ablation} compares the final distilled skeleton with the dense candidate skeleton. Their similar SA and PC scores show that distillation preserves the recovered animation quality while removing redundant joints. Alongside \cref{tab:rig_ablation} in the main paper, replacing Hard Concrete gates and expected $L_0$ penalty with $L_1$ regularization substantially worsens J2B because $L_1$ couples joint-motion magnitude to sparsification, and removing symmetry regularization also worsens J2B.

Across three optimization seeds on humanoid RigXL meshes, RfM obtains a J2B of $3.53 \pm 0.14$ ($\times 10^{-2}$), and across five seeds on all 24 RigXL meshes, postprocessed joint counts are identical with seed-to-seed J2J of $0.6 \times 10^{-2}$. Rerunning the pipeline from unposed meshes sampled from existing animations (using horizontal video flipping in place of $L_\text{sym}$) yields rigging and animation scores comparable to canonical inputs (\cref{tab:supp_animation_ablation} and main-paper \cref{tab:rig_ablation}).

\section{Notes on Geometry-Based Baselines}
Quantitative comparisons against Pinocchio~\cite{baran2007automatic} and Mesh Contraction~\cite{au2008skeleton} on humanoid RigXL meshes are reported in \cref{tab:geo} of the main paper. RfM outperforms both classical geometry-based baselines across J2B, J2J, and B2B, showing that video motion priors yield skeletons aligned much more closely with reference rigs than static medial or contraction heuristics alone. Notably, Pinocchio requires a predefined humanoid skeleton template and therefore cannot rig arbitrary OOD assets, whereas RfM selects skeletal structure directly from the dense medial initialization and video prior without category templates.
\section{User-Study Protocol}
We recruited 18 participants to evaluate the quality of the generated skeletons. For each input mesh, participants were shown skeletons produced by all compared methods using identical rendering settings and the same standardized viewpoints. Method identities were hidden, and the order of methods was randomized independently for each evaluation. Participants rated each result on a five-point Likert scale according to three criteria: completeness, whether the skeleton represented all visibly articulating parts of the object; conciseness, whether it avoided redundant or unnecessary joints; and correctness, whether the joint locations and connectivity were anatomically or structurally plausible for the input shape. A score of 1 indicated very poor performance and a score of 5 indicated very good performance under the corresponding criterion.
\section{Implementation Details}
\begin{table}[t]
    \centering
    {\small\setlength{\tabcolsep}{4pt}\begin{tabular}{@{}>{\raggedright\arraybackslash}p{0.56\columnwidth}ll@{}}
\toprule
Hyperparameter & Symbol & Value \\
\midrule
Voxel resolution
    & $N_x,N_y,N_z$
    & $256$ \\
Gaussian smoothing standard deviation
    & $\sigma$
    & $3.0$ \\
Minimum consecutive-joint spacing
    & $d_{\min}$
    & $2 \times 10^{-2}$ \\
Number of nearest joints for RBF skinning
    & $K$
    & $3$ \\
Hard Concrete temperature
    & $T_{\mathrm{HC}}$
    & $1.0$ \\
Hard Concrete lower stretch limit
    & $\gamma$
    & $-1 \times 10^{-1}$ \\
Hard Concrete upper stretch limit
    & $\zeta$
    & $1.1$ \\
Spatial sparsity radius
    & $r$
    & $1 \times 10^{-1}$ \\
Junction-merging distance
    & $d_{\mathrm{junction}}$
    & $3 \times 10^{-1}$ \\
Motion-smoothness weight
    & $w_{\mathrm{smooth}}$
    & $1 \times 10^{4}$ \\
Symmetry weight
    & $w_{\mathrm{sym}}$
    & $1 \times 10^{4}$ \\
Ground-penetration weight
    & $w_{\mathrm{ground}}$
    & $1 \times 10^{5}$ \\
Gravity weight
    & $w_{\mathrm{gravity}}$
    & $1 \times 10^{2}$ \\
Self-crossing weight
    & $w_{\mathrm{crossing}}$
    & $1 \times 10^{5}$ \\
Sparsity weight
    & $w_{\mathrm{sparse}}$
    & $5.0$ \\
\bottomrule
\end{tabular}}
    \caption{\textbf{Hyperparameter values used by our pipeline.}}
    \label{tab:supp_hyperparam}
\end{table}
We run our method on a single A100 GPU with 40GB VRAM. We set $N_\text{warmup}$ to be 2000 steps per prompt, and $N_\text{refine}$ to be fixed 3000 steps. During training, we jointly optimize Hard Concrete logit $x_n$, joints rotation sequences $\mathbf{R_e}$, and RBF skinning radius $r_n$. We optimize our model using Adam optimizer with learning rate of $\mathbf{R_e}$ and $r_n$ being 0.001 and 0.2 for $x_n$. We linearly decay the kinematics and skinning model learning rates from 0.001  to 0.0001 during warmup phase. Their learning rates are set to a constant 0.001 during the refinement phase to allow for quick adaptation to changed skeleton topology. All hyperparameter values are listed in \cref{tab:supp_hyperparam}.
We use ModelScope T2V~\cite{wang2023modelscope} to extract the SDS gradient. Each optimized video contains 20 frames, corresponding to 2 seconds at 10 frames per second. At every optimization step, we render the animated mesh at a resolution of $256\times256$ from three randomly sampled camera views. The cameras are placed on a sphere around the character, with a random azimuth and an elevation sampled between $-20^\circ$ and $5^\circ$. We use a $45^\circ$ field of view and a camera distance of three to four normalized units, depending on the geometry of the input asset. Each camera remains fixed relative to the character throughout the video, preventing camera motion from being interpreted as object motion by the video prior.

We use classifier-free guidance with a guidance coefficient of 100. The negative prompt is set to ``rubber, worst quality, inconsistent motion, blurry, jittery, distorted''. At each iteration, the diffusion timestep is uniformly sampled from the middle $96\%$ of the noise schedule, excluding the lowest and highest $2\%$ to avoid unstable gradients at extreme noise levels. The rendered videos are normalized to $[-1,1]$ and encoded using the frozen VAE of the video diffusion model. Both the VAE and denoising network remain frozen throughout optimization.
\section{Further Results}
\begin{figure*}[t]
    \centering
    \includegraphics[width=\linewidth,height=0.88\textheight,keepaspectratio]{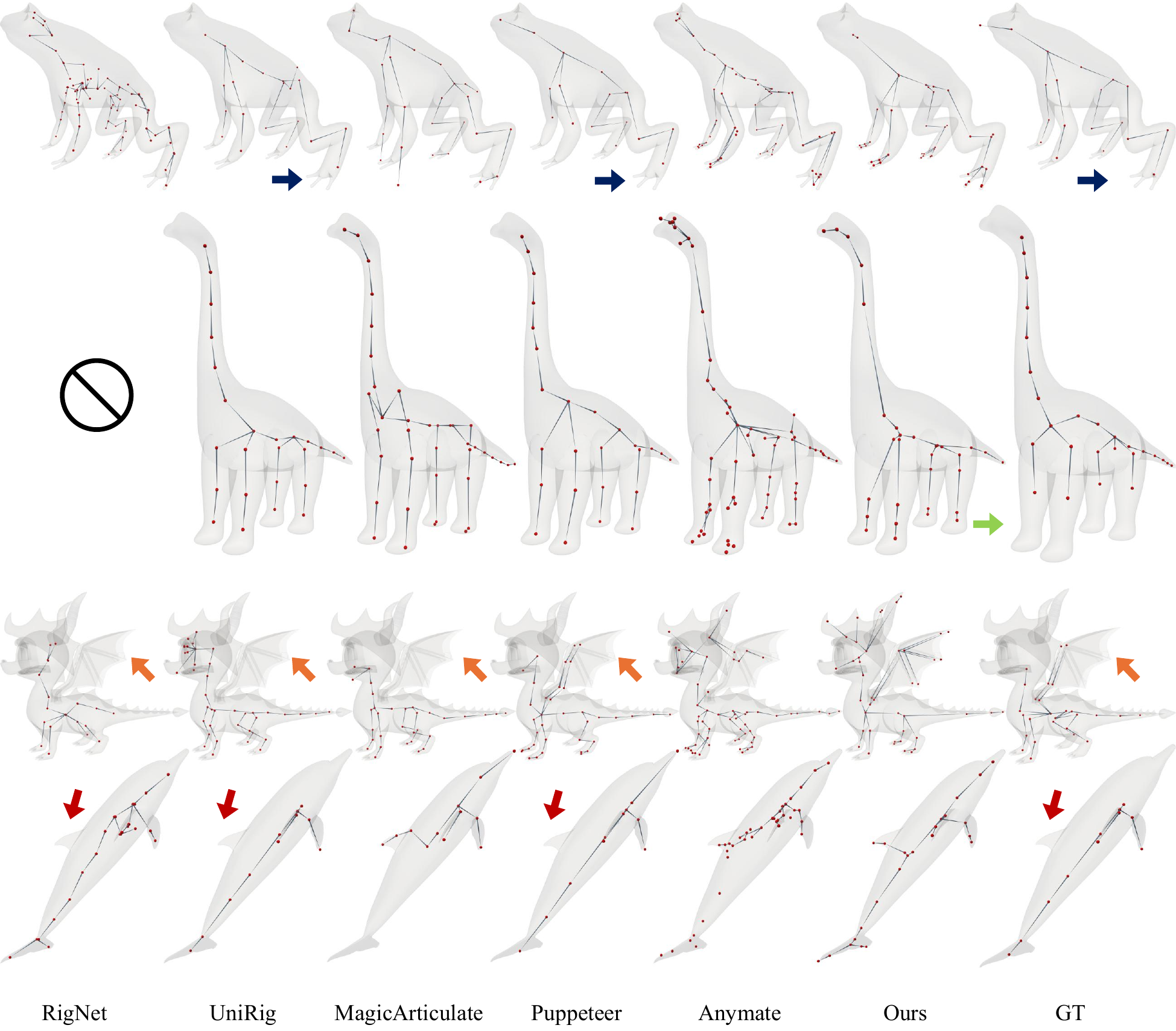}
    \caption{\textbf{Examples of imperfect ground-truth skeletons in
RigXL.} Arrows identify missing or anatomically inconsistent joints and
corresponding errors produced by supervised baselines. A stop symbol
indicates that a method failed to produce a plausible skeleton.}
    \label{fig:gt_flaw}
\end{figure*}

\cref{fig:gt_flaw} shows flawed GT skeletons. The frog, dinosaur, baby dragon, and dolphin lack skeleton for toe, foot, wings, and back fin respectively. Our method was unaffected by the flawed GT, whereas learning-based methods sometimes share the same flaw patterns as the ground-truth skeleton.

\begin{figure*}[t]
    \centering
    \includegraphics[width=\linewidth,height=0.88\textheight,keepaspectratio]{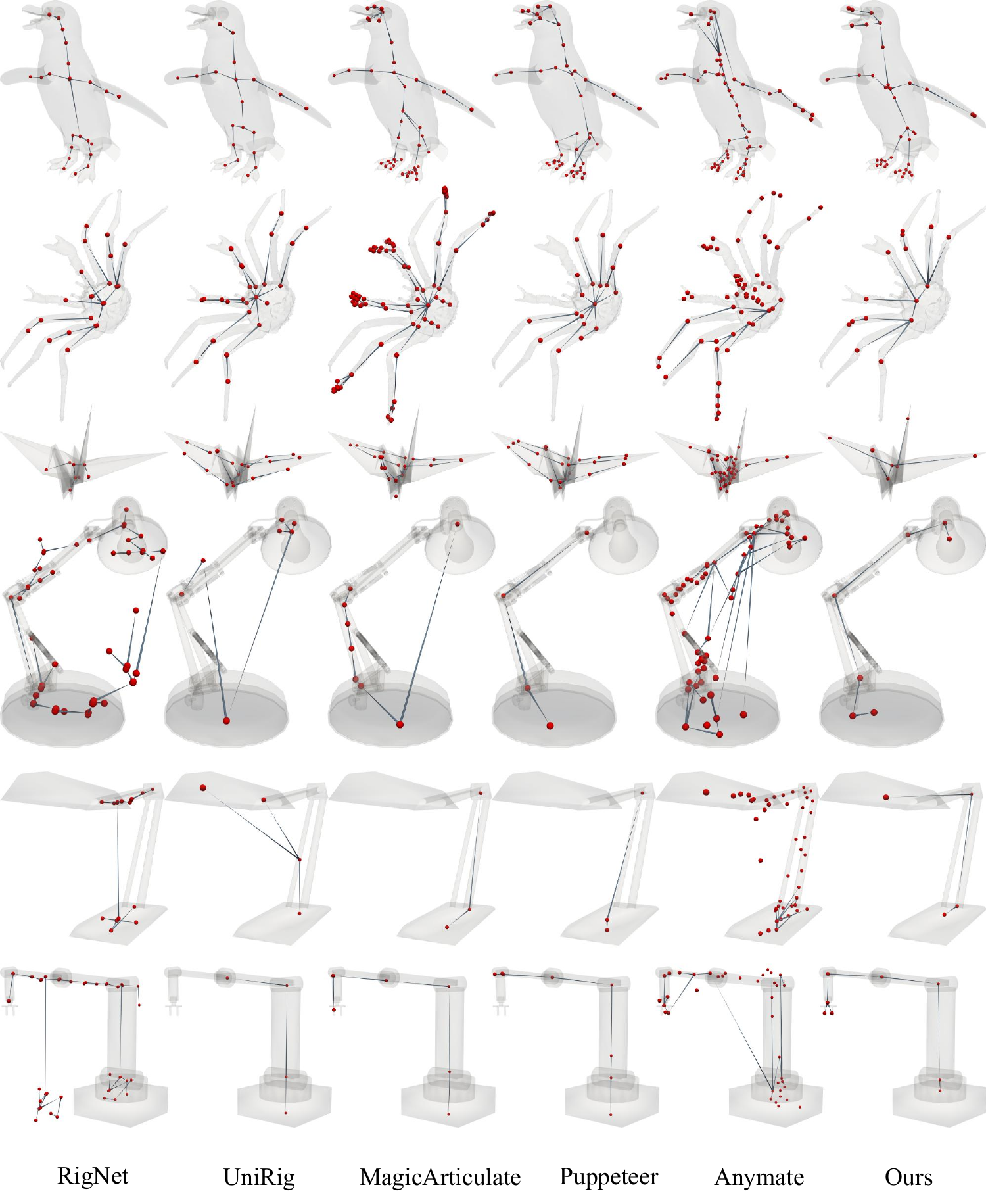}
    \caption{Further zero-shot qualitative comparison on OOD data.}
    \label{fig:ood1}
\end{figure*}

\begin{figure*}[t]
    \centering
    \includegraphics[width=\linewidth,height=0.88\textheight,keepaspectratio]{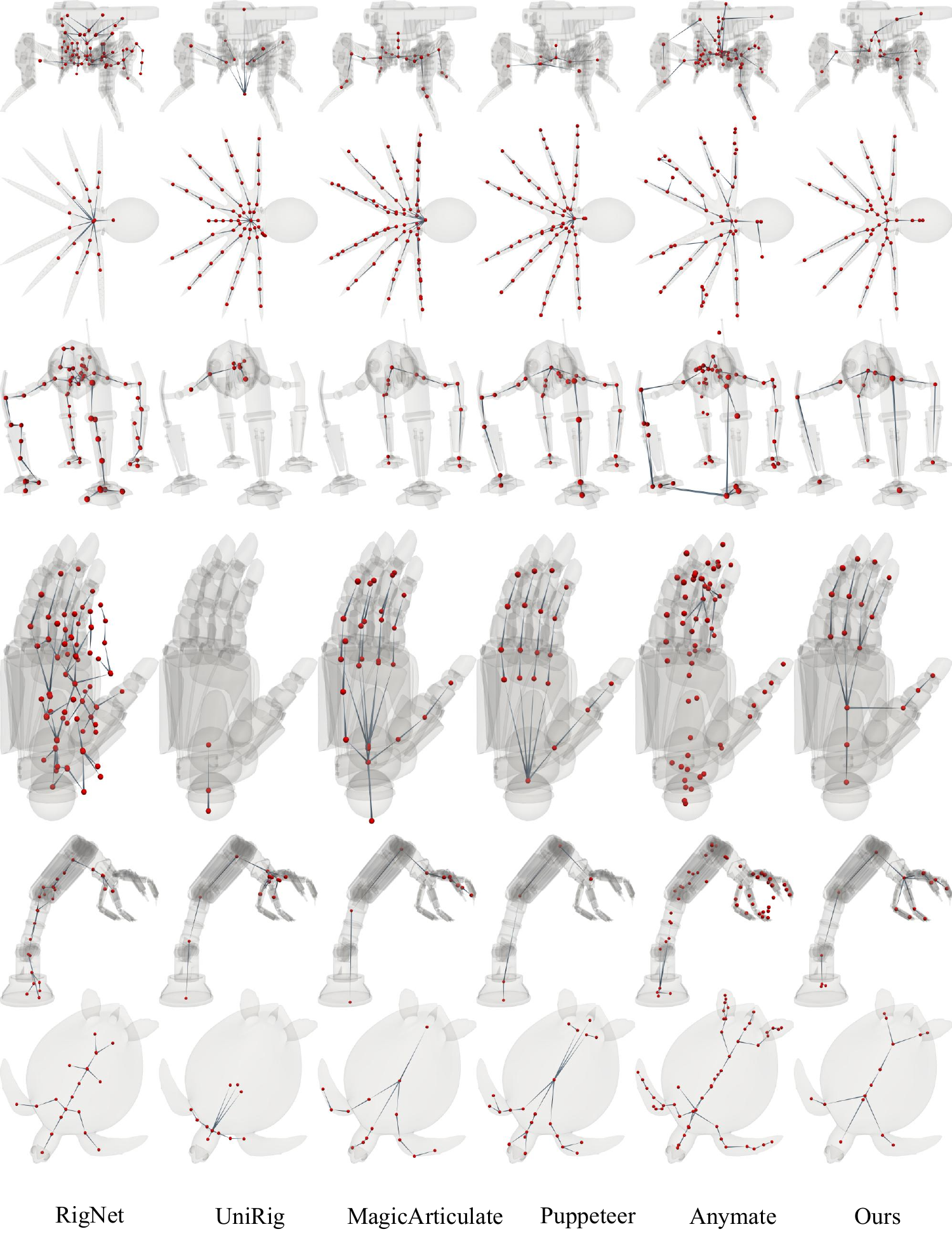}
    \caption{Further zero-shot qualitative comparison on OOD data.}
    \label{fig:ood2}
\end{figure*}

\begin{figure*}[t]
    \centering
    \includegraphics[width=\linewidth,height=0.88\textheight,keepaspectratio]{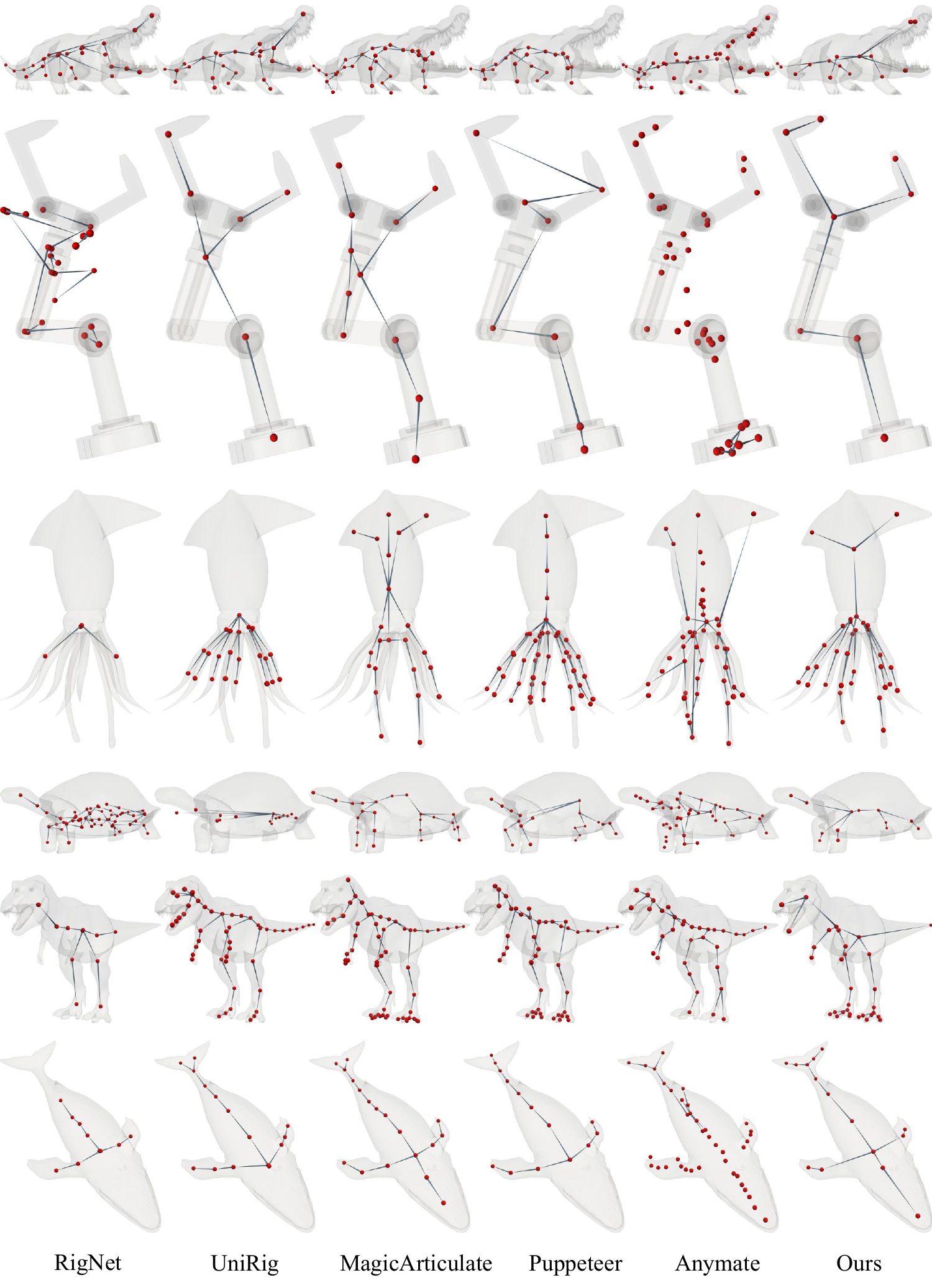}
    \caption{Further zero-shot qualitative comparison on OOD data.}
    \label{fig:ood3}
\end{figure*}

\cref{fig:ood1,fig:ood2,fig:ood3} show further qualitative comparisons of OOD meshes. We found that learning-based methods could fail for very simplistic input meshes, e.g. the mesh of a lamp, while providing detailed skeletons for in-distribution data. Our method, on the other hand, exhibits consistent robustness to general meshes.

\end{document}